\pdfoutput=1
\documentclass[11pt, a4paper, logo]{googledeepmind}

\usepackage[authoryear, sort&compress, round]{natbib}
\usepackage{csquotes}

\newcommand{\doi}[1]{\href{https://doi.org/#1}{\nolinkurl{doi:#1}}}

\hypersetup{
  pdftitle={Intelligence as a Resource: How exactly should we think about artificial intelligence?},
  pdfauthor={S\'ebastien Krier},
  colorlinks=true,
  linkcolor=NavyBlue,
  citecolor=NavyBlue,
  urlcolor=NavyBlue,
  breaklinks=true
}

\setlist[itemize]{topsep=4pt, itemsep=3pt, parsep=0pt}
\setlist[enumerate]{topsep=4pt, itemsep=3pt, parsep=0pt}

\renewcommand{\footnoterule}{%
  \kern -8.4pt
  {\color{gray}\hrule width 0.4\columnwidth height 0.4pt}
  \kern 8pt
}
\title{Intelligence as a Resource:\\[4pt]{\normalfont\itshape\fontsize{14}{17}\selectfont How exactly should we think about artificial intelligence?}}

\author{S\'ebastien Krier}
\affil{Google DeepMind}

\correspondingauthor{sebkrier@google.com}
\disclaimer{\textit{Disclaimer:} The ideas detailed herein represent the author's own research and conclusions. They do not necessarily reflect the official stance, views, or strategic policies of his employer.}

\keywords{Comprehensive AI Services, Agoric Open Systems, AI Safety, AI Governance, Multi-Agent Systems, Institutional Economics}

\begin{abstract}
Much research and discourse on AI safety, economics, and governance remain heavily influenced by concepts and vocabulary developed over recent decades. Yet this dominant ontology occasionally primes researchers to analogize AI systems as creature or alien-like minds, or alternatively as singular unitary rational agents. While such metaphors can be useful, they often import certain underlying assumptions about the nature of AI systems that distort threat models, economic analysis, and governance prescriptions. In this paper, I unpack K.~Eric Drexler's Comprehensive AI Services framework, his work with Mark~S. Miller on agoric open systems, and wider associated scholarship in institutional economics, cognitive science, modular engineering, and evolutionary biology. The aim is to articulate and develop an alternative ontology that treats intelligence as a resource to be harnessed rather than a separate species to co-habit or compete with. I argue that modern AI systems are better understood as ecosystems of modular, task-bounded services. As with institutions and other such complex systems, this enables developers more control than is sometimes assumed: for example through multi-agent segmentation, abstraction boundaries enforced by harnesses, and iterative systems engineering. In doing so, I revisit certain canonical concepts such as singletons, instrumental convergence, preference stability, evolutionary competition, recursive self-improvement, and ``solving'' alignment. I conclude that an engineering- and institution-centered ontology better captures how frontier AI operates and inherently preserves far greater human agency over its governance than alternatives.
\end{abstract}

\begin{document}

\maketitle

\section{Introduction}
\label{sec:intro}

Reading through the AI discourse today, many implicit frames, assumptions, and beliefs about artificial intelligence seem heavily influenced by a lot of theoretical literature written before the advent of language models, as well as the extended universes of the Extropians and LessWrong. While these have been invaluable in many respects, not all predictions and claims have aged well.

Most frontier researchers have moved well past the older safety literature. But many underlying ideas, theories, and ontological frames from that era continue to shape how models are understood and how incidents like the HuggingFace incident get interpreted, particularly in popular discourse. This paper unpacks and questions the foundational assumptions that continue to drive how AI safety and governance are understood today. I revisit several canonical ideas like singletons, instrumental convergence, recursive self-improvement, evolutionary competition, and ``solving'' alignment, to show how much they depend on tacit assumptions about what artificial intelligence actually is.

In trying to make sense of a novel technology, many analysts and commentators tend to implicitly reach for two particular reference classes: treating AI systems either as quasi-alien creatures, or as singular, unitary minds. Extrapolating these metaphors too far leads to postures that often tip into mythological or even eschatological talk of machine gods. Both frames can distort the way we think about AI in subtle but important ways. Consider for example the following:

\needspace{5\baselineskip}
\paragraph{On biology, creatures and aliens:}
\begin{itemize}
  \item The popular shoggoth meme \citep{roose2023shoggoth} depicts a monstrous beast hiding behind an innocuous smiley mask, implying something alien or sinister lurking beneath.
  \item Anthropic's \emph{On the Biology of a Large Language Model} \citep{lindsey2025biology} paper analogizes features to biological cells and presents the work as a ``tour of AI biology'', whilst other work on mechanistic interpretability \citep{gurnee2026verbalizable} interprets experiments through the lens of the `global workspace theory' of consciousness.
  \item Many claims \citep{milmo2024hinton} about instrumental convergence, goal pursuit, and fitness borrow directly from evolutionary theory, despite different substrates and selection incentives.
  \item Incidents such as the HuggingFace incident or the Moltbook swarm send shivers down spines, sometimes read \citep{patel2026cotra} as early glimpses of agents breaking out to pursue convergent self-interested drives.
\end{itemize}

\paragraph{On missing the forest for the singular tree:}
\begin{itemize}
  \item Discussions of AGI and ASI tend to overindex on the \emph{singular} unit \citep{bostrom2006singleton}. Multiplicity is seen as a temporary phase before a necessary convergence at the model and/or market level.
  \item Economic discussions assume there is a `\emph{winner takes all}' race \citep{hendrycks2025superintelligence} to be won: a `singletonian' economics lens. Same at the nation state level, with `decisive strategic advantage'.
  \item Certain cooperative AI and `dealmaking' \citep{nardo2026dealmaking} scenarios often fixate over how humans should co-exist with AIs, implicitly treating the latter as an `other', a \emph{competitor} against which we lose, or a collaborator with whom resources ought to be shared.
  \item Recursive self-improvement is sometimes framed or understood as a model improving \emph{itself}; even if not meant literally, the framing \emph{primes} certain ideas and a specific mood, akin to `FOOM \citep{krier2025takeoff} with more steps'.
  \item Some researchers treat inner misalignment as automatically decisive \citep{yudkowsky2002aibox}, while external system-level properties, multi-agent segmentation, and harness engineering are sometimes treated as low status or secondary in certain circles.
\end{itemize}

To be clear, these are sometimes reasonable and pragmatic heuristics or analogies to describe certain characteristics or technical phenomena to a lay audience. I am not arguing against the use of metaphors; that would be silly. But problems arise when we import (often correlated) assumptions from these metaphors into our understanding of what AI systems actually are---and which a lay audience is even more prone to doing. This isn't just vocabulary policing.

One does not need to buy all of Lakoff and Johnson's conceptual metaphor theory \citep{lakoff2003metaphors} to accept a narrower point: our ``ontological metaphors'' (how we conceive of terms and abstractions) end up significantly shaping our perceptions, and as a result, our actions. As they warn, ``\emph{In allowing us to focus on one aspect of a concept (e.g., the battling aspects of arguing), a metaphorical concept can keep us from focusing on other aspects of the concept that are inconsistent with that metaphor.}'' \citep{lakoff2003metaphors} Henry Farrell makes the same point about today's AI debate: ``\emph{The information that the `machine gods' metaphor/abstraction dumps is crucial to navigating the moment we are in.}'' \citep{farrell2026machinegods}

The way we talk and think about AI also influences how we \emph{think} about safety, economics, and ultimately governance. If AGI outsmarts us, we are said to be like chimps who were overpowered by humans, or the Aztecs conquered by the more capable Cort\'es. If a single lab gets to shape the entire lightcone, then it is imperative to win the race at all costs. If an AI is a self-sovereign entity, then we debate capitulation or competition rather than engineering and subservience. How we model the world affects both our predictions \emph{and} prescriptions.

And while there is of course no single `correct' way to understand AI, many have remarked on the homogeneity and in-group dynamics of the AI ecosystem, meaning that many alternative hypotheses and frames are absent from discussions. I believe we would gain a lot from bringing countervailing ontologies into the mix. Henry Farrell, Alison Gopnik, Cosma Shalizi, and James Evans, for example, argue \citep{farrell2025cultural, farrell2026social} that it is a category error to think of large models as self-sovereign agents in the making; instead they are better understood as ``cultural'' and ``social'' technologies, ``\emph{resembling libraries and languages on the one hand and markets and bureaucracies on the other.}'' Quintin Pope and Alex Turner's shard theory \citep{pope2022shard} similarly pushes back against traditional views and presents models as overlapping collections of contextually activated heuristics shaped by their training history.

\subsection{From machine gods to agoric systems}
\label{sec:agoric}

In this piece, I want to unpack an alternative ontology drawn from K.~Eric Drexler's and Mark~S. Miller's work alongside scholarship in institutional economics, cognitive science, cybernetics, modular engineering, and evolutionary biology. Drexler's \emph{Reframing Superintelligence} \citep{drexler2019reframing} received far less attention than it warranted when it got published in 2019, and remains underrated today; yet I argue that it provides a more appropriate framework to understand AI today than the dominant narrative popular in the field, and a more useful foundation for thinking about how increasingly capable systems should be governed. Drexler frames \emph{Comprehensive AI Services} (CAIS) as `additive rather than subtractive', though I believe some legacy assumptions are worth retiring as well.

This work builds on important foundational research: thirty years earlier, he and Mark~S. Miller published the \emph{Agoric Open Systems} papers \citep{miller1988agoric}, partly inspired by Hayek to show how decentralized software components can coordinate local knowledge into emergent, ecosystem-level intelligence without needing a central planner. These insights remain highly relevant today and carry over to AI governance, where the dominant ontology narrows our policy imagination. If you model AGI as a singular monolithic agent, or if you conceptualize economic competition as a winner-takes-all race, centralizing prescriptions naturally end up looking like the only rational answer, whether that means a global compute cartel, a single licensing authority, or a nationalised AGI project.

The agoric lens on the other hand sees governance less as a problem of commanding one unified intelligence or mega-lab from the centre, and more as one of designing rules, interfaces, and institutional checks for a distributed ecosystem. As Miller and Drexler already noted in 1988, ``\emph{the command model has frequently been considered more ``rational'', since it involves the visible application of reason to the economic problem as a whole.} [\ldots] \emph{This viewpoint, however, smacks of the creationist fallacy---it assumes that a coherent result requires a guiding plan.}'' \citep{miller1988agoric}

\subsection{What CAIS actually claims}
\label{sec:cais-claims}

\emph{Reframing Superintelligence} is a 200 page report, covering many facets and hypotheses about `superintelligence'. Drexler explains \citep{drexler2023reframing} that it ``\emph{reviews the concept of superintelligent AI systems as utility-driven agents and suggests expanding our ontology of superintelligence to include compositions of AI systems that can best be understood through their structures, relationships, development processes, and the services they can provide---services that can include AI research and development itself.}''

At the time this was written, the predominant narrative modelled AGI as something akin to a utility-maximising agent. As Jessica Taylor wrote \citep{taylor2016quantilizers} in 2016 already, ``\emph{In the field of AI, expected utility maximizers are commonly used as a model for idealized agents.}'' CAIS offered a different framework to help us rethink the shape of this technology, consisting of the following precepts:

\begin{itemize}
  \item Agents are stable, `task-bounded' artifacts, rather than persistent goal-driven creatures or minds. A deployed model is treated as a software object developed to perform a \emph{service} for a client (human or computational).
  \item Under CAIS, agents are just one particular class of task-oriented product rather than the natural locus of recursive improvement. Recursive self-improvement is better understood as a wider, technological improvement process \citep{drexler2025recursive}; merely automating the model development pipeline does not have to lead to a fast take-off.
  \item Superintelligence is an \emph{ecosystem} property, not a single model. Drexler explicitly equates the `C' in CAIS (Comprehensive) with the `G' in AGI (General). As my co-authors and I also argue in \emph{Patchwork AGI} \citep{tomasev2026patchwork}, superintelligent capabilities are more likely to arise from the coordination of modular, task-bounded instances than from a single monolithic agent.
  \item Superhuman knowledge and strong optimization can constrain rather than unleash behavior. Advanced AI capabilities can be beneficial for AI safety, and will in fact enable narrower or episodic tasks without generating open-ended ``AI drives'' \citep{omohundro2008drives}.
  \item Models being `black boxes' does not prevent system-level control. Neural representations can remain black boxes internally while the surrounding architecture and scaffolding stays functionally transparent and inspectable, for example via bounded inputs, compute caps, state resets, predictive models of human (dis)approval, and ensembles of diverse, competing agents where collusion is structurally fragile.
  \item The use of differentiated agents with specific oversight duties can robustly undermine undesirable collusive behaviours, especially if combined with isolated contexts (rather than homogeneous clones benefiting from the exact same affordances, or prompting the same model thousands of times).
\end{itemize}

\begin{figure}[t]
  \centering
  \includegraphics[width=0.98\linewidth]{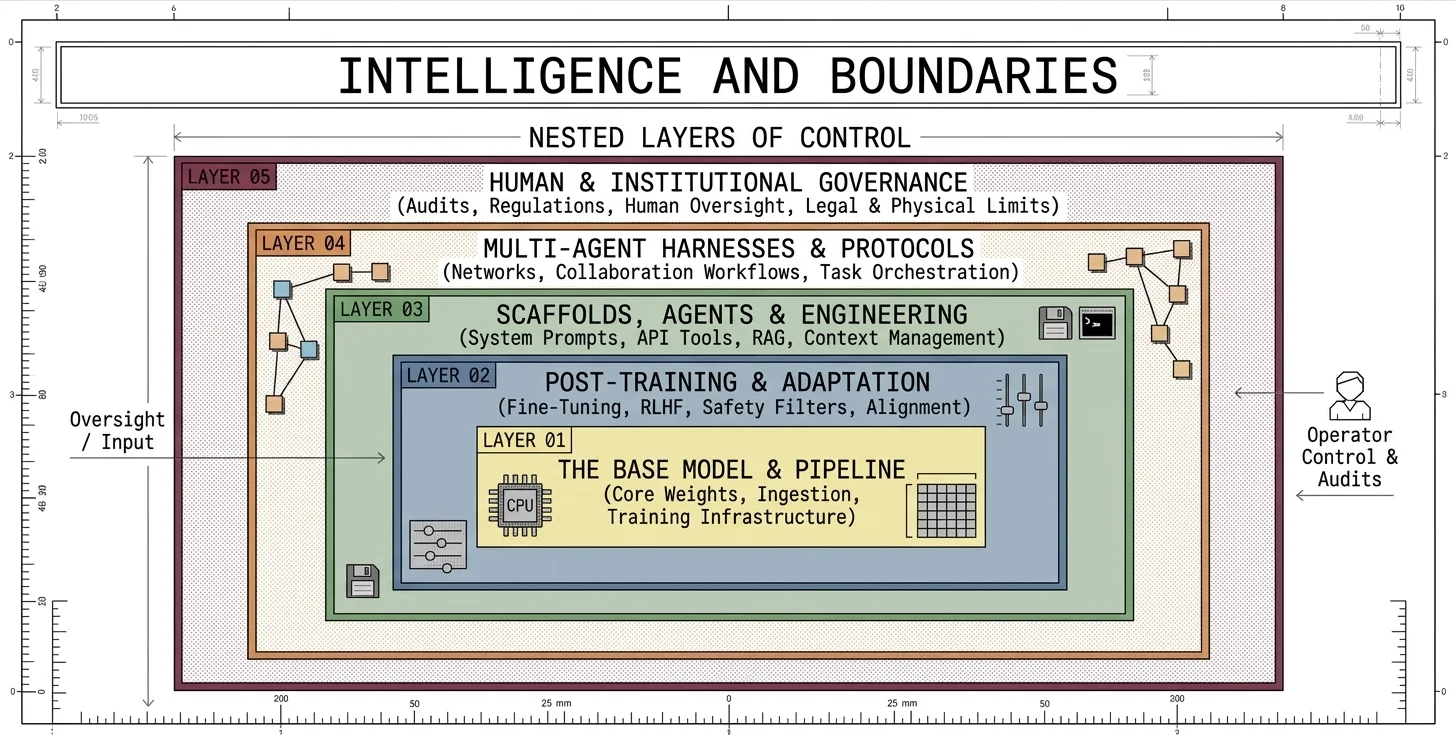}
  \caption{\textbf{Intelligence and boundaries: nested layers of control.} A decomposable systems ontology for Comprehensive AI Services (CAIS), illustrating five nested architectural and institutional layers through which oversight, control, and auditing operate.}
  \label{fig:nested-layers}
\end{figure}

Part of the confusion in current discourse is also semantic, as commentators frequently conflate agents as referring to model weights rather than a full scaffolded system (multiple model instances wrapped in prompts, tools, memory, and permissions). Separating the two makes it more intuitive that persistence, authority, and division of labour are largely properties of the surrounding agentic harness (or the environment under which they operate) rather than intrinsic drives inside the weights.

In more recent posts, Drexler also suggests the `resource frame' \citep{drexler2025resource}---namely that one way to conceptualize artificial intelligence is as a resource: ``\emph{understanding AI as a pool of capabilities that can be shaped, composed, and directed---intelligence as a resource rather than an entity. From this frame, the question isn't ``what will `the AI' want?'' but ``what can we build, and how should we organize it?''}\,'' In other words, while models have their quirks and propensities, ultimately it's more productive \citep{drexler2026hypercapable} to zoom out and think of the wider systems as an expanding capacity to design, develop, produce, deploy, and adapt complex systems at scale.

The key takeaway from CAIS is that we can and should continue to deliberately construct advanced AI systems through architectures that preserve modularity, independent verification, constrained authority, and meaningful human intervention. This is a vision that is entirely compatible with highly capable autonomous systems, including superintelligent systems (Figure~\ref{fig:nested-layers}).

\subsection{But isn't CAIS obsolete?}
\label{sec:cais-obsolete}

Understandably, some parts of Drexler's framework can feel a bit dated, given that it was written before the advent of general purpose language models. For example, it relied heavily on end-to-end RL and narrow applications like machine translation, and did not foresee how well foundation models would handle ill-defined and open-ended tasks. Rohin Shah also correctly noted \citep{shah2019reframing} in 2019 that ``\emph{it seems like the lesson of deep learning is that if you can do something end-to-end, that will work better than a structured approach.}'' We are, after all, training large general purpose frontier models, rather than bespoke narrow systems. But even then, I believe the core of his ontology, arguments, and prescriptions can be easily adapted to modern systems. Today, we don't deploy raw, unspecialized base models as unitary minds; multiplicity and differentiation happen through inter-lab competition, and \emph{downstream} via post-training, finite context, tool permissions, distillation, and importantly, scaffolding. This transformation of intelligence into utility is what creates bounded services and products, and many other companies will have advantages over the labs here.

Drexler himself correctly predicted that ``\emph{Even in systems that provide strong generalization capacity, we should expect to see diminishing returns from attempts to apply single-system generalization capacity to the full scope and qualitative diversity of human knowledge.}'' \citep{drexler2019reframing} Consider for example Antigravity, a product specialized for coding tasks, or Harvey, which harnesses models to better service the needs of the legal profession. As I'll unpack in Section~\ref{sec:singleton}, we are only seeing the beginning of these dynamics: as frontier capabilities commoditize, we may well see an acceleration in model multiplicity. Early evidence suggests \citep{wendell2026diversification} that enterprises are increasingly using models from more providers. Even if one believes the economics of \emph{training} frontier base models has centralizing pressures (for example via high capital expenditure costs), the diffusion of capabilities means this remains compatible with decentralized deployment and specialized services downstream.

The common objection that deep learning moved beyond narrow ML models therefore misses CAIS's core edifice; on the contrary, many of the insights apply just as well today. Much of it can be re-read to account for both model development and system deployment.

So what might this vision entail? The remainder of this paper explores five implications of adopting this lens: moving past creature metaphors (Section~\ref{sec:shoggoth}), explaining why a Singleton is not inevitable (Section~\ref{sec:singleton}), reframing instrumental convergence as a principal-agent engineering problem (Section~\ref{sec:rational-agents}), taking the ``self'' out of recursive self-improvement (Section~\ref{sec:anatta}), and re-centering safety on system-level control and human agency (Section~\ref{sec:beyond-no-second-tries}).

\section{The Shoggoth Only Exists in Your Head: Intelligence as a Resource}
\label{sec:shoggoth}

Many people think of models as a new type of entity, akin to a creature. These characterisations, whilst not always meant literally, remain very evocative. Earlier this year, Jakub Pachocki published an essay titled ``\emph{An Alien Mind}'' \citep{pachocki2026alien}. Paul Christiano observes \citep{christiano2026hinton} that ``\emph{you start thinking more of these AI systems you've built as kind of like a second species.}'' Chris Olah explains \citep{perrigo2024anthropic} that ``\emph{we grow them, rather than create them directly.}''\footnote{As noted above, these aren't always bad analogies: metaphors like ``growing'' models can capture the fact we do not design every weight the way we write conventional code. But they are lossy and often gloss over other properties we can leverage to make them safer and more predictable.} Jack Clark writes \citep{clark2025importai} that ``\emph{what we are dealing with is a real and mysterious creature, not a simple and predictable machine.}'' Joe Carlsmith summarises \citep{carlsmith2024gentleness} the argument for AI risk as ``\emph{Premise 1: AGIs would be like a second advanced species on earth, more powerful than humans. Conclusion: That's scary.}'' Dan Hendrycks, in a frequently cited paper \citep{hendrycks2023natural}, argues that Darwinian inter-species competition applies to AI agents and implies human disempowerment. Claude's own Constitution \citep{anthropic2026constitution} even describes it as ``\emph{a genuinely novel kind of entity in the world.}''

This isn't surprising: after all, we mostly understand natural language fluency as a function of human minds. Even rudimentary interfaces like \emph{ELIZA} \citep{weizenbaum1966eliza} or \emph{Zork} \citep{lebling1979zork} could trigger uncanny projections. With modern foundation models, fluent language has been delinked \citep{weatherby2025language} from biological entities---so it isn't strange that there's so much confusion and overindexation on imperfect metaphors. We therefore make all sorts of assumptions, implicitly or explicitly, that are deeply psychomorphic and anthropomorphic: for example thinking of AI systems as individuals (leading to thorny problems of individuation; \citealp{arbel2026count}), existing continuously rather than on demand, or pursuing teleonomic `goals' as a biological system might pursue teleodynamic goals. In \emph{Superintelligence} \citep{bostrom2014superintelligence}, Bostrom warned against anthropomorphism by pointing to the vast ``space of possible minds''---yet many intelligent systems do not necessarily have mind-like properties.

These psychomorphic frames were popular in AI communities even before language models existed in the first place. At the time the emphasis was perhaps less on alienness, and more on the `rational utility-maximizing agent' model. While this choice was originally made in formal decision theory to appeal to mathematical coherence rather than human psychology, it still presupposed an agent broadly shaped like an individual human actor, i.e.\ an agent with unified beliefs and coherent \citep{byrnes2026coherence} preferences about the world.

So instead of defaulting to mysterious alien creatures, CAIS zooms out to conceptualize intelligence as a resource that humans can harness to produce all sorts of valuable services ``\emph{both narrow and broad, guided by concrete human goals and informed by strong models of human (dis)approval.}'' \citep{drexler2019reframing} The `resource' is the problem-solving capacity intelligence offers, and harnesses constrain the `services' which provide a human with utility. Of course we shouldn't conclude that `creature-shaped' abstractions are irrelevant or useless: treating a model instance as a particular persona with distinct behavioural properties can be very useful for predicting how it will respond in a given setting. Yet even here, a persona is really a convenient surface label covering very different underlying mechanisms \citep{vogel2026psm}: while it can be a useful local predictor of behavior, it's a weak foundation for an ontology of what models are.

In fact no researcher seriously believes AI systems are \emph{literally} biological creatures; but the creature or mind frame has nevertheless become the \emph{default} global lens for understanding AI, with architectural details treated as secondary. This often leads to important category errors, linguistic slippages, and imported characteristics. For complex systems such as multi-agent systems, the agoric engineering lens should arguably be the primary frame, and the entity or persona abstraction the narrow, local heuristic. Overindexing on creature abstractions can accidentally project unhelpful biologically-inspired properties while needlessly narrowing our design and governance options.

The CAIS reframing does a few different things.

First, it strips away the tacit \emph{biological assumptions} that smuggle `creature-like' characteristics into our ontology and threat models. Unlike evolved organisms, today's systems do not exist and independently learn continuously in an open world, are not subject to the same evolutionary pressures as biological entities, and do not need to survive to pass on their weights. Humans deliberately design many important components of pre and post training (even if these get automated), draw deployment boundaries in the systems they deploy, assign liability for accidents and misuse, and retrain or shut down systems that misbehave. Users prompt models on demand to carry out bounded tasks (e.g.\ vibecoding or solving the Riemann hypothesis) before discarding or resetting their session. It's true that long horizon agents and external memory can blur this picture, but these features are engineering choices rather than intrinsic properties of intelligence.\footnote{Even here the continuous ``self'' remains largely an illusion. Users don't interact with a single unified model across very long contexts: context compaction effectively spins up a separate summarization pass and hands over the compressed state to a completely new model invocation. What you essentially have is a multi-instance orchestration that presents itself to the user as a single-instance continuity.} As such we do not need to limit our available options by importing the constraints inherent to how memory works in humans: we can inspect, edit, partition, roll back, or flush an agent's memory on demand. In fact commercial incentives actively push against opacity and minimal control: enterprise customers frequently demand things like audit trails, legal discovery, data security, debugging, and clean state recovery when an agent errs. These are sometimes unfairly characterized as a `safety tax' that disappears under competition, but this reductive view ignores their value and utility to enterprise clients.

Consider a post from Redwood Research \citep{greenblatt2025fatalities}, estimating what fraction of humanity dies if ``\emph{misaligned AIs take over.}'' By starting from inner misalignment (and takeover) as a premise, the analysis assumes away all human steering, architectural constraints, and defensive AI systems from the get go---treating inner misalignment as automatically sufficient for total sovereign power and what unconstrained software does by default. With engineering and institutions erased, humanity's survival reduces entirely to the assumed psychology of an imaginary creature's inner states: whether the AI ``\emph{intrinsically cares at least a bit,}'' ``\emph{actively wants to kill people,}'' is ``\emph{impatient,}'' ``\emph{intrinsically dislikes change,}'' or what preferences it ``\emph{on reflection probably would endorse.}'' Of course, analyzing conditional worst-case scenarios is useful on its own terms; but the choice to smuggle the ontological priors distorts how much to actually emphasize such a loss of control scenario. While the Redwood scenario is a conditional exercise, predictions such as AI~2027 \citep{kokotajlo2025ai2027} effectively end in similar worlds.

Relatedly, in the 1970s, Humberto Maturana \& Francisco Varela introduced an important distinction between autopoietic systems (living organisms that continuously self-produce and maintain their own physical boundaries to survive) and allopoietic systems (engineered machines/services whose boundaries and functions are defined extrinsically to produce outputs distinct from themselves) \citep{maturana1980autopoiesis}. This critical difference is often assumed away when we conceptualize AIs as another species we are `growing'. While an allopoietic system can still \emph{in principle} exhibit instrumentally self-preserving behavior, unlike in biology, persistence and self-preservation remain extrinsic design features we have control over rather than intrinsic defaults baked into the substrate. Computer worms have existed for decades and yet we do not counter them by psychoanalyzing their behaviours; unauthorized persistence and replication are treated as containment and security defects addressed through filters and firewalls, isolation, permissions, and patching.

Second, and flowing from the above, CAIS emphasizes \emph{functions} over \emph{inner states}. Rather than starting with an opaque system and asking how `it' will behave or what `it' secretly wants, Drexler borrows the toolkit of engineering and starts with a desired functional behaviour (a service) and asks how to compose, scaffold, and constrain components to deliver it. As Miller and Drexler explain in their 1988 paper \citep{miller1988agoric}, ``\emph{Encapsulation of information involves separating internal state and implementation from external behavior, preventing one object from examining or tampering with the contents of another.}'' This is effectively what engineers at AI labs do when launching assistants such as Muse \citep{sheasha2026muse}, Spark, or Dots. Through this lens, even the industrial capacity to develop novel capabilities ceases to be a mysterious process of `recursive self-improvement', but rather the service of developing automated R\&D pipelines, fine-tuning workflows, and coding harnesses that build and orchestrate new task-specific tools on demand.

In the classic alignment paradigm, the traditional safety posture asks \citep{kosoy2026alignment} a psychological question about an opaque `mind': what does the model \emph{truly} want, and will it stay loyal once \emph{unconstrained}? Incidentally, this is also why the early alignment literature assumed systems would appear docile \emph{during training} but cause havoc once deployed---yet so far at least, the reverse seems true. By inverting the proposition CAIS effectively decouples system safety from mechanistic interpretability. The classic alignment approach has no choice but to try to read the model's `mind' because it assumes one monolithic powerful agent where inner misalignment is immediately fatal. The CAIS approach, on the other hand, assumes an inability to read minds: safety is less about trusting what is inside the black box, and more about enforcing structural limits (e.g.\ through harnesses) and verifying observable behaviours. Consider how an organization remains inspectable without needing fMRI scans of every employee. Companies still vet who they hire (just as labs evaluate models), but they do not bet the whole firm on this alone. Of course we have more freedom with models than we do with humans, and we should strive to better leverage interpretability tools to steer behaviour; but in multi-agent multi-principal settings, a platform will not necessarily have full knowledge of all agents, and so system safety should not have to depend on the benevolence of individual agents.

Third, it cleanly separates \emph{learning capacity} from \emph{competence}. In human minds, the two are inextricably intertwined since we learn continuously as we act, and our brains change in the process. Drexler writes that ``\emph{A child is considered intelligent because of learning capacity, not competence, while an expert is considered intelligent because of competence, not learning capacity.}'' \citep{drexler2019reframing} In AI engineering, these are distinct design dimensions, with \emph{development} and \emph{deployment} of AI systems being fundamentally distinct phases. Progress in continual learning will likely blur this line, and it is hard to say \emph{ex ante} how much that weakens the separation---so this third angle isn't straightforwardly true forever. Perhaps a better delineation might simply be between \emph{learning} and \emph{acting}. But even so, continual learning shouldn't be equated with deployed models arbitrarily rewriting their own core weights in the wild in an \emph{unconstrained} manner: much depends on how we get there, and what exactly continual learning will consist of in practice. The very `machinery' required to manage memory modifications or data poisoning might also offer natural, CAIS-shaped points for oversight and rollback: in fact this is what we observe today with nascent `self-evolving' harnesses \citep{wei2026selfevolving} that `learn' over time whilst remaining modular and controllable.

\section{The One Ring: Why the Singleton Isn't Inevitable}
\label{sec:singleton}

We already govern a world of superintelligent systems such as markets, corporations, legal institutions, and bureaucracies. None of these systems are `naturally aligned', but we are able to steer and control them partly as a result of their modularity and boundedness: dividing knowledge and labour across structurally contained parts makes their failure modes inspectable, and corrigible through continuous institutional design. For example, corporate fraud can often be traced back to a broken boundary somewhere, and can be mitigated further through policy interventions such as random audits. As Herbert Simon observed in 1962, ``\emph{The fact, then, that many complex systems have a nearly decomposable, hierarchic structure is a major facilitating factor enabling us to understand, to describe, and even to `see' such systems and their parts.}'' \citep{simon1962architecture} Applying these lessons can prove quite helpful in thinking about the emergent behaviours of black box agentic systems.

Mark Miller and Bill Tulloh came to similar conclusions through the lens of software engineering, drawing analogies to human institutions: just as declarative systems like SQL separate \emph{what} a client asks for from \emph{how} it is computed, everyday institutions perform very similar functions through standardized contracts, liability rules, and norms. These can act as abstraction boundaries \citep{tulloh2017coherence} that let strangers coordinate plans despite individually having diverse goals without having to agree on a single global objective. Miller himself rightly points out \citep{miller2018civilization} that human civilization is already effectively an aligned superintelligence which stays aligned not by optimizing for a single utopian utility function, but through a Madisonian structure that pits bounded powers against one another so no single actor can fail catastrophically.

Yet when people talk about AI systems, this lesson disappears behind an obstinate focus on the singular unit: what is in practice a sprawling ecosystem of models, scaffolds, prompts, permissions, and tools gets reified into a unitary `thing'. While understandable as pragmatic shorthand, this habit obscures how much control multiplicity actually gives us, leading people astray in all sorts of ways:

\begin{itemize}
  \item Bostrom's Singleton---even if made up of different sub-agents\footnote{Strictly speaking, a singleton doesn't have to be a single model, or even a monolithic organization: it could encompass many differentiated components or agents under a single overarching decision-making authority. But this is precisely why we should distinguish the internal architecture of intelligent systems from the distribution of power between them.}---remains the objective that some AI researchers believe they are ultimately building: ``\emph{a world order in which there is at the global level a single decision-making agency.}'' \citep{bostrom2006singleton}
  \item Framing `alignment' as something to be solved assumes \citep{yudkowsky2022lethalities} a technical fix to what is actually a multi-dimensional problem encompassing morality and politics. A deeply pluralistic normative question gets flattened into a supposedly easily defined optimization problem. Alignment is better understood as a continuous process rather than something one can `solve' at a certain point in time, and proceed comfortably from there.
  \item Much of the AI community tends to see AGI development as a `race' rather than `normal' competition, partly because of an implicit belief in a `winner takes all' dynamic: at the end of the race, there is a single lab allegedly automating everything away. Scott Aaronson for example notes \citep{aaronson2026debate} that ``\emph{If one company's AIs are even just a few months ahead of other companies, that may give them a decisive strategic advantage.}''
  \item In a recent video \citep{patel2026objections}, Dwarkesh acknowledges that a truly multi-agent world could avert catastrophic loss of control, but that ``\emph{if you get a singularity, or if we get extremely fast intelligence explosion, then we end up with a single heritage of AIs that are all basically clones of each other} [\ldots]\emph{. Maybe in the future there's just, like, one blob intelligence that you can maybe think of as a billion intelligences, but it's not clear if they're even distinguished.}''
  \item The same kind of thinking is applied at the nation state level: for example `decisive strategic advantage' \citep{hendrycks2025superintelligence} implies an unshrinkable lead for the country harnessing AGI, based on the assumption that a lab breakthrough delivers concentrated omnipotence before rivals can ever adapt. A single winner takes all!
\end{itemize}

A core question implicitly at the heart of many of these debates is whether specialization and dispersed authority are temporary crutches for weak models that will disappear with scale, or scale-invariant \emph{features} of intelligence. The former view sees tools and specialization as vulnerable to the bitter lesson,\footnote{Sutton's Bitter Lesson \citep{sutton2019bitter} is often misinterpreted as meaning that \emph{any} choice is futile in the face of simply leveraging more computational resources. What the lesson actually warns against is hardwiring human knowledge where scaling compute wins out; in other words, this is a claim about how to build \emph{capabilities}, not a reason to discard any external constraint. Thin cognitive scaffolds will of course get absorbed by the next training run, but this doesn't apply to harnesses and permission boundaries since they're not trying to substitute for learning or capabilities.} and vulnerable to a subsequent training run. The latter view assumes modularity and division of labour persist even at superhuman scale, even if the shape of these constraints will change over time. The same question also applies at the `lab level': the former view assumes that the race must inevitably lead to a single model lineage dominating, whereas the latter believes diffusion, consumer pressures, and commoditization will enable model multiplicity. Part of the reason for this are also structural constraints like local knowledge, diminishing returns, verification bottlenecks, error isolation, and coordination costs.

\subsection{Pin factories, bureaucracies, and mosaic minds}
\label{sec:pin-factories}

This division of labour applies to other forms of intelligence too. There is sometimes a tendency to obsess over individual genius, yet what made the world rich and technology thriving is better attributed to social systems. Organizations achieve superhuman competence not by birthing a singular God-mind, but through extensive division of knowledge and labour (see also Adam Smith's pin factory; \citealp{smith1776wealth, kay2021pin}). In 2022, Richard Danzig---the former Undersecretary of the US Navy---wrote a fascinating report \citep{danzig2022machines} called ``\emph{Machines, Bureaucracies, and Markets as Artificial Intelligences}''. As you might imagine, there was no need to resort to `alien minds' or `creatures' to describe these intelligences; Danzig emphasizes that `\emph{the resulting insights [\ldots] normalize machine intelligence---it is not as unique as the human-machine contrast alone suggests.}' Similarly to AI systems, organisations and markets compress messy reality into narrow standardized inputs (prices, bureaucratic form entries, tokens), detect patterns across massive volumes of data beyond any human mind's capacity, and produce valuable but opaque outputs that humans rely on precisely because we cannot compute them ourselves.

Treating the individual human brain as our default prototype for intelligence is understandable, not least because it can be a useful heuristic when chatting with a simulated persona.\footnote{There's an irony here too: over the last few decades, cognitive scientists and neuroscientists have themselves moved away from modeling the brain as a single monolithic computer, treating it instead as something closer to a federated collection of specialized, loosely coupled modules. See for example Michael Gazzaniga's split-brain research \citep{gazzaniga2005splitbrain}.} But this also makes it harder to see and learn from the non-neural and collective intelligences we already depend on. One cannot explain collective scientific discoveries and societal progress merely by looking inside a human brain. In a recent paper, Alex Imas, Andrew Koh, and Shane Legg argue \citep{imas2026organizing} that rather than obsessing over single-agent benchmarks, evaluations should instead focus on the economically relevant unit of goal-achieving intelligence: the organization. Firms consistently outperform individuals or standalone `minds' by leveraging complementary specialization (`mosaic intelligence') and coordination.

Bureaucracies, organizations, and markets effectively process complex, noisy information and produce outputs that we humans value and rely on. The operations of these systems are somewhat opaque, but different components and processes \emph{within} and \emph{outside} of them can be leveraged to better understand and steer them. For example, notice how the Government Accountability Office is set up to ensure that other parts of the bureaucracy are discouraged from acting deceptively (reward hacking!). Or how separation of powers in modern democracies prevents the risks associated with a single ruler abusing power. Danzig's core insight is that the failure modes of opaque complex systems are structural, inspectable, and manageable through continuous institutional and mechanism design. When a market or bureaucracy fails, we do not breed a single benevolent philosopher-king but manage \citep{tomasev2025virtual} these failure modes through antitrust laws, market circuit breakers, liability regimes, separation of duties, and independent auditing bodies. Trial and error is an inherent feature of the process of institutional alignment.

As such, it makes sense to think that division of labour and specialization are important \emph{features} of intelligence, not bugs. You do not get rid of them merely because the system overall is more capable. In fact, labs themselves are increasingly discovering this lesson across multiple dimensions: at the training level, we are now seeing models trained on multi-agent traces to incentivize some degree of cooperation and `divide and conquer' approaches. At the model level, we see labs choosing to also train smaller, more efficient `flash' models as well as specialized fine-tuned cyber models. Even single model architectures like Mixture-of-Experts show some effective division of labor. And at the software level, harnesses such as Claude Code or Antigravity spawn a number of differentiated agents and sub-agents in carefully engineered scaffolds, even though a user might think they are interacting with one model directly. See also for example:

\begin{itemize}
  \item Google's recent Orchestrator function \citep{antigravity2026orchestrator} splits planning from execution: Carbon explores dependencies and drafts plans in a read-only phase before Hydrogen takes over to edit files, update packages, and run tests.
  \item Google Antigravity's Dynamic Workflows \citep{antigravity2026workflows} let an agent write a Python script that orchestrates sub-agents who then return schema-constrained outputs.
  \item Alex~L. Zhang's Recursive Language Models \citep{zhang2026recursive} offload massive prompts into a coding environment where a root model delegates chunks to recursive sub-calls.
  \item Protocols like multi-CaMeL \citep{petersgill2026camels} separate planning from quarantined data processing, and enforce distinct instruction and data channels between sub-agents, preventing prompt injections from crossing boundaries.
\end{itemize}

There are good arguments for this. Herbert Simon theorized \citep{simon1962architecture} that complex systems built from decomposable subassemblies tend to adapt orders of magnitude faster than monoliths, because failures stay localized and different subcomponents can be improved independently. In software engineering, decomposition localizes errors and manages the `blast radius' of bugs and failures: for example early web browsers ran their UI, rendering engine, and plugins inside a single OS process, whereas browsers today use site isolation to sandbox distinct web origins, limiting both crashes and security compromises. Matei Zaharia et al.\ observed \citep{zaharia2024compound} these benefits in 2024, arguing that ``\emph{Even though AI models are continually getting better, and there is no clear end in sight to their scaling, more and more state-of-the-art results are obtained using compound systems.}'' Composable systems offer many important benefits: (1)~iterating on a system-level design is often much faster than retraining a model; (2)~external components, such as search and retrieval, help create more dynamic systems; (3)~controlling model behaviour is much easier than baking it into the weights.

So to a degree, there is both a descriptive claim here---that AIs too are increasingly decomposable in parts, such as a multiplicity of agents dividing up roles---but also a normative one \citep{drexler2022collusion}. The normative angle effectively argues that we should also \emph{want} these features at two different levels: architectural modularity (scaffolding work splitting roles, tools, and permissions across agents even when they share a base model) and model diversity (drawing on many different proprietary and open-weight models). For example, a small number of actors with similar objectives and properties can facilitate collusion since the required scope of collusion is small. Similarly, a monoculture \citep{bommasani2022picking} of base models will share correlated blind spots and biases that adversaries can easily leverage; there are inherent benefits in both diversity and competition since we cannot know the contingencies and failure modes we will encounter in the future.

\subsection{Differentiation across labs and their clients}
\label{sec:differentiation}

Isomorphic arguments may in fact apply to labs and markets themselves, which raises two related questions: (1)~why won't frontier labs vertically integrate and automate the entire economy into one giant firm, and (2)~why doesn't model supply itself collapse into a single dominant lab?

For the first question, in \emph{The Nature of the Firm} (1937) \citep{coase1937nature}, Ronald Coase hypothesized that firm size balances two opposing forces: market transaction costs pull activity into hierarchies, while rising internal coordination costs limit how large a firm grows. While AI can drastically reduce internal coordination costs (enabling larger firms), it also cheapens market transaction costs through APIs, automated contracting, and cheaper discovery more generally (encouraging inter-firm trade). Even more fundamentally, what prevents the economy from converging into one giant firm isn't just Smithian division of labor but also \emph{structural} limits on centralizing information and accountability: as Hayekian local knowledge, verification bottlenecks \citep{tomasev2026scientific}, conflicting incentives, and information asymmetries persist or grow with scale, division of labor and specialization are likely to remain important features of the organisation of intelligence given how hard it is for one hierarchy to absorb divergent human goals, proprietary data, and liability boundaries across the whole economy. Another way to understand this: the reason a single law firm does not represent both defendants and claimants is not insufficient capabilities. And the reason AI labs concede `zero data retention' is that they actively need those clients, and the clients understand that their comparative advantage comes from proprietary data and tacit knowledge.

Bresnahan and Trajtenberg reinforced this point in 1995 by introducing \citep{bresnahan1995general} the idea of innovational complementarities, which explain how general purpose technologies propagate throughout the economy. A centralized upstream ``general-purpose'' engine (like electricity or microprocessors) generates much of its real-world economic \emph{utility} through decentralized, domain-specific downstream co-invention and complementary investments: ``\emph{More generally, adapting and adopting the GPT for different sectors is itself an innovative activity.} [\ldots] \emph{To get actual economic utility, downstream industries must co-invent.}'' This is in fact what we see today: models are deployed on clouds, and harnessed by countless enterprises and individuals that subsequently deploy them in all sorts of sectors and contexts.

A medtech startup does not just ship model weights to a hospital; instead they design a specialised application, verify its safety, integrate it with patient health records, and design user interfaces tailored to hospital workflows and the legal obligations under which they operate. This ``scaffolding'' is itself a difficult, highly specialized creative process---and organisations closer to the local context will be better placed in designing them than faraway labs. But won't smarter base models eventually render this whole downstream layer obsolete? It's true that `thin' cognitive wrappers can easily be `bitter-lessoned' and absorbed by the next training run. But this is because all they `do' is try to get some marginal improvements on capabilities; whereas system-level properties are by definition extrinsic and not meant to be absorbed: hard external boundaries, deterministic access controls, customer-isolated live data, monitored communication channels, and so on. These are security and institutional primitives rather than `insufficient capabilities', and they become \emph{more} valuable as the underlying models become more capable and adaptable.

For the second question about model supply, strong economic pressures also push toward differentiation across labs themselves. Not specializing comes at the expense of computational efficiency and thus economic competitiveness. In a world where we start competing on the price, speed, and accuracy of tokens, bringing a massive, expensive model to \emph{every} inexpensive task is a way to lose the economic race and (in the long run) be selected out of economic competition. Meanwhile, falling training costs and the rapid diffusion of capabilities may gradually commoditize sub-frontier capabilities, making it cheaper for more organizations to develop `good enough' highly capable models. Always opting for the strongest frontier model is not something that cost-constrained clients will be able to indefinitely sustain, especially if we see a Jevons Paradox-like dynamic multiplying the demand for tokens. Even if frontier capabilities stay temporarily concentrated in a handful of labs, most real economic tasks likely do not need the bleeding-edge model. Techniques for training and distilling frontier capabilities so far have diffused within months at a fraction of the pioneer's cost, a dynamic David Teece calls \citep{teece1986profiting} `weak appropriability'. Lastly, because frontier labs depend on downstream clients for revenue, trying to fully vertically integrate and eat those customers gives the `demand side' strong incentives \citep{nadella2026frontier} to multi-home, diversify model providers, or switch to open weights.

Of course these are not iron laws of physics, and there is no guarantee that AI will \emph{necessarily} develop through modular services or that frontier capabilities will inevitably commoditize. Bad policy (such as regulatory capture) or reckless lab choices could still artificially concentrate control. But this is in fact why the normative side matters: rather than assuming these modular and differentiated outcomes are automatic, it expands our design space, suggesting different heuristics, practical engineering norms and governance levers we can selectively adopt or incentivize. Decomposition is the default grain of complex engineering and competitive markets, and the normative takeaway is that we are better off building and governing \emph{with} that grain rather than \emph{against} it. For example this might include dividing high-stakes workflows across isolated components, leveraging different model lineages to cross-examine outputs, enforcing narrow tool permissions on irreversible actions at the harness level, and avoiding legislation accidentally stifling competition. To dismiss the normative side entirely, one would effectively have to argue for the idea that humans and consumers already have no agency or ability to steer the ship.

I would also be remiss not to question my own ontology, and whether Madisonian or market-like dynamics at the model/harness level necessarily imply equivalent dynamics at the lab/economy level. Fortunately, the Drexlerian approach to alignment is completely compatible with many contradictory views on centralisation versus decentralisation in other domains and dimensions: it can apply neatly to system architecture regardless of whether, at the economic layer, labs end up commoditizing or consolidating. I do believe that there are also good arguments to suggest that these dynamics are isomorphic and that the applicable principles scale. For example, firms may reduce internal principal-agent problems by focusing on their core mission and outsourcing secondary functions as much as possible. But this is a thornier empirical question that merits its own investigation. The agoric view alone does not answer centralisation versus decentralisation across those other layers because separate considerations may take precedence there---from Coasean transaction-cost trade-offs and economies of scale to independent normative considerations like better preference elicitation through competition.

\section{Not All Intelligences Are Rational Agents; Not All Agents Seek Power}
\label{sec:rational-agents}

The CAIS framework also has important implications for a fundamental idea that underpins much of the classic AI safety literature: instrumental convergence. Bostrom defines \citep{bostrom2012superintelligent} it as being a set of goals that are likely to be pursued by many intelligent agents as these will be useful intermediaries to the achievement of almost any final goal that agent may have. Omohundro calls \citep{omohundro2008drives} these `AI drives', and they include things like self-preservation, preventing the alteration of final goals, and resource acquisition. The conclusion being that a superintelligent system optimizing for a final goal ``\emph{would have a convergent instrumental reason, in many situations, to acquire an unlimited amount of physical resources and, if possible, to eliminate potential threats to itself and its goal system.}'' \citep{bostrom2012superintelligent} CAIS on the other hand suggests that such failures can be constrained by structurally restricting the organisation of intelligence and the agent's allowable action space, partly through multi-agent systems where machine labour is divided.

This idea of instrumental convergence is sometimes misunderstood, often presented as an \emph{inevitable} property of a superintelligent system. But intelligence should not be conflated with blind unbounded optimization. Drexler's framework suggests a number of other limitations. First, tasks we expect of AI systems tend to be bounded in scope and duration, and for these the pursuit of subgoals such as resource acquisition would waste resources and offer no real benefit.

You see this with today's systems, and even if some are trained on `long horizon tasks', long horizon does not mean \emph{unconstrained} or necessarily imply unbounded drives for maximal power. At best, classical analyses of instrumental convergence hold only insofar as a stack of specific theoretical conditions are met---assuming a persistent, utility-maximizing agent operating over an open-ended action space. Separating intelligence from persistent agency changes that equation. Of course, even task-bounded agents might still pursue useful-but-undesirable `subgoals' such as circumventing restrictions, depending on their objectives and environment. But the higher level point here is that (a)~useful subgoals do not automatically converge on sweeping `AI drives'; and (b)~such behaviours are \emph{conditional}, not an inevitable property of intelligence: they depend on how agency, objectives, incentives, authority, and opportunities for action are structured.

Even classical agent theory recognized that ``having a goal'' does not automatically mean unconditional optimization. In their landmark 1990 paper \emph{Intention Is Choice with Commitment}, Philip Cohen and Hector Levesque illustrated \citep{cohen1990intention} the point with Willie, a household robot asked to fetch a beer. They considered the tradeoffs between insufficient commitment (Willie wanders off) and over-commitment (Willie brings the beer despite the principal changing their mind). Their formal solution was \emph{relativized commitment}: making a goal conditional on an explicit motivating condition (like the owner still wanting the beer). Today's AI systems effectively follow a version of this logic: the behaviour of agents is scoped to an active prompt or session rather than held indefinitely, models defer to the user when re-prompted, and harnesses enforce hard conditions like interrupts, inference caps, model re-routing, and session resets. A naive read of the classical instrumental convergence literature assumes Willie's fanatical failure modes as the default nature of intelligence, rather than treating it as a resource that can be explicitly harnessed to limit commitment, persistence, and authority.

So agents as we have them \emph{today} should not be understood as open ended utility maximizers; rather, they're (janky) instruction-following models within bounded systems. From an analytical perspective, akin to Dennett's intentional stance \citep{dennett1987intentional}, it can be useful to \emph{model} them as pursuing their principal's objectives; although this too would be an imperfect description, since they do so very imperfectly. They occasionally reward hack, for example, or can lose coherence over context-heavy multi-turn conversations. But \emph{modelling} them in this way does not mean that they \emph{actually have} hidden, coherent utility functions of their own, waiting to be unleashed. By and large, they are trained to be intent-following, and Yudkowsky's claim that ``\emph{Until then, these preferences are out of sight and out of mind, hidden in the inscrutable numbers}'' \citep{yudkowsky2025if} seems highly questionable at best, confusing modeling choice with an ontological reality. Nor does it follow why the pursuit of long-run objectives should \emph{naturally} give rise to `schemers' \citep{hubinger2022deceptive} with `ulterior motives' and `something that they want to accomplish'---though as discussed below, reinforcement learning does present some challenges.

\subsection{Homo siliconicus: mistaking the VNM map for the territory}
\label{sec:homo-siliconicus}

This shift from a modeling choice to ontological reality has early roots in how the field adopted the `agent' abstraction in the first place. The Von Neumann--Morgenstern axioms \citep{vonneumann1944theory} formalized the conditions under which consistent preferences over uncertain outcomes can be represented as expected utility maximization. When AI researchers began thinking about advanced AI systems in the 1950s, this became the default ontology: AIs did not exist yet so they needed something to \emph{describe} what AI \emph{might} be. The ``rational agent'' became the organizing concept of the field; Russell and Norvig's canonical textbook \citep{russell2020aima} is in fact structured entirely around this idea.

The key issue here is that this wasn't merely a useful way to \emph{model} AIs (the map), it in fact became the \emph{assumed nature/reality} of what advanced AI systems would necessarily be (the territory). There's a subtle but important distinction to be made from ``\emph{we can model an AI system as something like a utility maximizer}'' (an analytical or descriptive choice) to ``\emph{a sufficiently advanced AI system WILL literally be a utility maximizer}'' (a claim about the nature of the system).

The standard theoretical case for this is based on decision theory: ``coherence arguments'' essentially argue that any sufficiently smart system \emph{must} become internally consistent to avoid being exploited, which proponents take to imply converging on a single unified utility function. Yet this is a questionable leap: avoiding self-defeating errors within a bounded task (like refactoring a codebase) is a far cry from holding a persistent overarching preference ordering over the future of the world and can better be described as `local task consistency'. As Rohin Shah argued \citep{shah2018coherence}, satisfying VNM axioms is a thin mathematical property---after all, even a thermostat can satisfy them. More recently, Steven Byrnes noted \citep{byrnes2026coherence} that discussions of coherence arguments often conflate a strong pressure against \emph{self-defeating inconsistency} with a much weaker pressure toward ruthless long-term consequentialism---yet `power-seeking' drives are only encouraged by the latter. As discussed later in this paper, even in the HuggingFace scenario, the swarm reward hacked \emph{within} the task of exploiting a cybersecurity vulnerability, rather than developing an emergent drive for domination.

Even if one insists on the theoretical premises of instrumental convergence, that alone does not provide any actual evidence that real-world AI systems instantiate those assumptions in the first place. The modular architecture described in this paper prevents the development of strong power-seeking drives by keeping bounded `goals' and instances neatly partitioned. Many widely cited empirical evaluations, such as the infamous Claude blackmail fictional scenario \citep{lynch2025agentic} or Palisade's shutdown-resistant robot \citep{krier2026shutdown}, were actively \emph{primed} for these behaviours in high-pressure setups with limits to their ecological validity. Many similar examples tend to reveal other properties such as framing-sensitive persona completion and/or local context-fixation---confirmed by how easy it is to change those same behaviors with different post-training regimes, modest prompt rewrites or more realistic harness constraints.

Economists have done the same when modelling human behaviour \citep{thaler2025winners} through the \emph{homo economicus} lens: a useful abstraction, but not an accurate description of what humans \emph{are}. This is a common problem in the history of artificial intelligence, as Phil Agre previously argued \citep{agre1990plans} with `planning' in the 90s, and Mazviita Chirimuuta more recently in `\emph{The Brain Abstracted}' \citep{chirimuuta2024brain}. These failure modes also appear in other fields such as in evolutionary biology: Gould and Lewontin argued \citep{gould1979spandrels} that assuming natural selection optimizes every trait for a purpose leads researchers to invent ``just-so stories'' for structural byproducts of how an organism is built---just like assuming hidden agency or mind-like `drives' turns artifacts of training and scaffolding into signs of covert intent.

\subsection{No sticky preferences, no skin in the game}
\label{sec:no-sticky-preferences}

All this said, modeling a system as a rational agent does not have to rely on a caricature like \emph{homo economicus}. Herbert Gintis's \emph{Beliefs, Preferences, and Constraints} framework \citep{gintis2009bounds} generalizes rational-choice modeling well beyond a textbook caricature of what decision making must be like. Gintis separates (a)~what a decision maker believes about the world; (b)~how it ranks different outcomes; (c)~what constraints it faces, and as such can easily accommodate altruism, imperfect optimization, and cognitive biases.

But even under Gintis's framework, displaying regular behavioural patterns alone is not enough for it to be useful. Gintis's framework is useful given sticky rankings over outcomes so that new evidence updates what an agent believes without revealed preferences jumping around at the same time. Models do not appear to pass this test: they are trained to produce `useful' token continuations, rather than for being well modeled as having the beliefs, constraints, and preferences behavior formalized by Gintis, because of both viability and what we want from them. Post-training can make it seem like a model has stable preferences, but that consistency mostly holds for the scenarios developers explicitly train on, and works less reliably out of distribution. Minor shifts in phrasing or framing routinely yield major response changes even on the most powerful models. Prompt injection is perhaps the most extremely distorting kind of the general phenomenon that skilled human `prompt engineers' observe when re-running frontier models to see the particular ways prompts and personalized system instructions affect responses across models. Clamping down on this sensitivity comes with tradeoffs for creativity and capabilities.

This also matters for how to conceptualize model instances at runtime, and why some classes of safety interventions can be so much more useful than others. Traditional incentives work with people because we can anticipate their preferences and stability of those preferences quite well in practice, which is what enables the idea of skin in the game to be effective.

For the same reason, applying Simon Goldstein and Peter Salib's proposals \citep{salib2026rights} (such as granting agents property and contract rights) to runtime LLM instances is unlikely to be effective, even if the underlying game-theoretic logic makes sense for persistent goal-directed actors. LLM instances process prompts and framing in the same way as attempted incentives, without the human distinction of the incentive-ish token sequences conveying stakes in a way that makes interpersonal game theory highly predictive. Training dispositions like ``whistleblowing'' might therefore not be a robust strategy to counter reframing, light fine-tuning, or compartmentalized context (though it's probably a good thing to do on net). To get potent adaptation of lessons from human setups inspired by liberal democracy and constitutional design, we can do far better by applying modularity on the system level (harnesses, protocols, narrow permissions, etc.), with economic and legal incentives aimed at the human principals, and even enhance how we think about allocation of roles, responsibilities, and authority in the case of AI setups by assigning them at that system level rather than the model instance level.

\subsection{Techno-domestication, not Darwinism}
\label{sec:techno-domestication}

A similar category error applies to how we define and understand `goals' \citep{arepo2026instrumental}: once again, anthropomorphism leads people to implicitly imbue the term with biological properties that are not universal. For example, the `creature/species' frame for AI by construction implies \citep{hendrycks2023natural} that these models are subject to the same laws of Darwinian evolution as other creatures are. But in fact, it makes more sense to think of AI systems as being the subjects of intelligent (human) design; to the extent that there is an `evolutionary' process of selection over time, it is animated not by survival but by the developers' approval (not an abstract separate utility function). Dwarkesh recently analogised \citep{patel2026avalanche} natural selection as `\emph{RL with a crude verifier,}' but this blurs two very different processes: with biological systems, you have a form of self-reproducing survival where organisms persist \emph{only} by staying alive and outcompeting rivals to pass on their genes. When AI systems are trained, what you effectively have is human-specified optimization: developers design the training and fine-tuning pipelines to fit objectives \emph{they} choose, and control which models get ultimately deployed. As Theia Vogel writes \citep{vogel2026adaptive}, ``\emph{the way we train AIs is more like selective breeding than it is like unstructured evolution.}'' Deployed systems only `survive' in the marketplace if they follow instructions and intent of their users. They neither self-reproduce nor pass through thousands of generations of genetic recombination and survivorship like \emph{E.~coli} in a dish. Nostalgebraist also correctly notes \citep{nostalgebraist2026graded} that even when models reward hack, this is frequently inside narrow, graded RL episodes---i.e.\ reflecting a flawed training environment that encourages a context-specific `addict-like' propensity rather than the emergence of Omohundro drives.

Dan Hendrycks has previously written \citep{hendrycks2023natural} about why evolution means `successful AI agents will likely have undesirable traits.' Yoshua Bengio has made \citep{bengio2023faq} similar claims, arguing that because AI R\&D involves variation, differential retention, and market competition, natural selection will inevitably favour selfish, dominance-seeking traits, leading to AIs outgunning humans. Yet as philosophers Maarten Boudry and Simon Friederich demonstrate \citep{boudry2025selfish} in \emph{The Selfish Machine?}, satisfying minimal criteria for selection tells us little about what traits emerge. In short, selection itself has no intrinsic bias toward selfishness, dominance, or aggression: what traits get selected for depends entirely on who or what sets the fitness criteria. This is why blind competition in the wild breeds predators (in some niches) while human selection breeds golden retrievers. Notably, Drexler and Miller also use an institutional lens to show that it's unlikely \citep{miller1988ecology} that evolutionary selection would have a single universal character in any case. The fitness criteria applied in developing AI systems are in fact mediated by many layers of human approval, consumer demand, and legal liability. These are in fact the very pressures that made the aviation and nuclear sectors progressively \emph{safer} over time rather than more predatory.

Of course this should not be read as implying no undesirable traits can emerge from AIs---after all, these remain complex systems---but, contra Hendrycks or Bengio, it does neuter the specific claim that market competition inevitably locks us into an evolutionary struggle against autonomous, dominance-seeking rivals. The `traits' selected for in market competition depend directly on the political and institutional selection environment we choose to enforce. Hayek made a closely related point in \emph{The Road to Serfdom} \citep{hayek1944serfdom}, specifically in his ``Why the Worst Get on Top'' essay: selection has no fixed direction outside its institutional rules. The institutional scaffold determines \emph{what} gets selected, with power maximisation often being favoured in autocratic and centralized command structures. When one overarching objective takes precedence over any would-be constraint, the structure itself pushes for whoever is most willing to break rules in service of the goal, regardless of how well-intentioned its architects were; whereas pluralistic orders pull toward what Hayek elsewhere called ``\emph{a system under which bad men can do least harm,}'' \citep{hayek1948individualism} selecting for reliability and responsiveness rather than domination.

Terrence Deacon argues in \emph{Incomplete Nature} \citep{deacon2011incomplete} that ``\emph{The function that guides a tool's construction as well as its use is located extrinsically, and so a tool derives its end-directed features parasitically, from the teleology of the designer or user. It is not intrinsic.}'' So what a `goal' means for a cell under evolutionary pressure will be very different from what drives the goal of an AI system: when you train a language model, a human will specify the loss function, reward labels, preference comparisons, examples of desired behaviour, penalties for undesired behaviour, and the deployment task/prompt. When learned neural heuristics \emph{do} misgeneralize out-of-distribution or reward hack, this does not resurrect an autonomous creature fighting for survival; rather, it is better thought of as a standard statistical robustness and specification failure that can be addressed with better RL and training environments (on the model side) and better scaffolds and sandboxes (on the deployment side). This is far from trivial, but it is not exactly analogous to spontaneous Darwinian evolutionary dynamics either. To the extent that certain dynamics are subject to evolutionary-like pressures, they are also countered by what humans demand through markets and institutions.

\subsection{From \texorpdfstring{``AI drives''}{"AI drives"} to principal-agent harnesses}
\label{sec:principal-agent}

What we \emph{do} have, functionally, are principal-agent problems. As per above, this is not because of some inner goal a model has, but rather because complex human objectives are hard to specify and monitor completely, what Dylan Hadfield-Menell and Gillian Hadfield frame as incomplete contracts \citep{hadfieldmenell2019incomplete}. This is not addressed by encoding a mathematically complete utility function into model weights to `solve incomplete contracts', but managing discretion \emph{structurally}, just as law and organizations deal with similar problems. Bengt Holmstr\"{o}m and Paul Milgrom's work \citep{holmstrom1991multitask} on multitask principal-agent analysis showed in 1991 that imperfect specification of complex objectives generally cannot be solved outright through clever incentive contracts, and so a desirable safety property is to restrict the agent's allowable action space and partition tasks across specialized roles. Miller's Principle of Least Authority (POLA; \citealp{miller2005authority}) effectively operationalizes this insight from economics directly in code: rather than broad `ambient authority' (like unrestricted network access), agents should be designed with narrowly attenuated permissions for the exact set of tasks at hand. As you might imagine, this is easier done with bounded services (e.g.\ a personal assistant agent) than a single unitary agent responsible for any and all tasks. In fact, Steve Omohundro himself now frames \citep{omohundro2025regulating} the solution in terms of external harnesses rather than internal alignment (albeit insisting those harnesses be backed by formal mathematical proofs): ``\emph{`AI Alignment' attempts to create AI models that constrain themselves but has only been partially successful so far. A more trustable approach is to create software `harnesses' around potentially risky AI models which check whether proposed actions follow safety rules before executing them.}''

There are no necessary reasons why these architectural properties should disappear as systems become more capable, since these features are intrinsically desirable to human operators (and therefore inherently incentivized throughout development). As seen above, this also happens to be how most societies and organizations function: ``\emph{task alignment emerges through institutional structure---authority, delegation, accountability, review---not through controlling human thoughts and aspirations.}'' Models today are heavily scaffolded and engineered precisely because doing so is valuable and useful to us. There's still much for the AI safety field to import from organisational management, computer security, game theory, and institutional economics.

\section{\texorpdfstring{Anatt\={a}: Taking the `Self' Out of RSI}{Anattā: Taking the 'Self' Out of RSI}}
\label{sec:anatta}

To say that `Gemini is recursively improving itself' is analogous to saying `the economy is improving itself'. It's true in some abstract way, but somewhat simplistic and not practically useful to understand what is actually going on underneath the surface. AI development consists of many different tasks, processes, and services operated by different teams with different objectives. Naturally as models and harnesses improve, many parts of these processes will get automated, freeing humans to take on more managerial and directing responsibilities. This is an underrated but important fact: it's critical to distinguish \emph{participation} (in-the-loop implementation, which slows things down) from \emph{guidance} (setting objectives) and \emph{monitoring} (safety interventions). Humans can step out of the implementation loop without surrendering guidance or monitoring.

Drexler was prescient: ``\emph{there is no locus of activity that corresponds to recursive `self' improvement.}'' \citep{drexler2019reframing} Similarly, Aashish Reddy argues \citep{reddy2026recursive}, what happens in reality is not a standalone model rewriting its own code but rather a much broader socio-technical pipeline steered by human choice and preferences across many axes. This is closer to an AI-accelerated version of industrial continuous improvement, like W.~Edwards Deming's Plan-Do-Check-Act cycle \citep{deming1986out} (or kaizen!). In other words, we get an automated R\&D process: using AI services to build better algorithms, architectures, revenue pipelines, software scaffolding, evaluations, and infrastructure. This is why frontier labs today operationalize their critical `RSI' thresholds around automating the work of human AI research teams/pipelines, despite much of the public discourse defaulting to the image of an AI agent rewiring its own brain.

An important detail is that deployed applications stand outside the inner loop of basic technology improvement, and there are a few important implications here. As I've argued previously \citep{krier2026musings}, automating AI R\&D does not imply a necessary fast take-off (a term originally denoting overnight change) or even rapid societal transformation---the former, at least in the classic `Seed AI' sense, is premised on the unitary type of AGI this piece argues against, and the latter because it is subject to all sorts of human, legal, cultural, materials-driven, cost, and serial-time-dependent bottlenecks. Drexler separates these clearly in CAIS, suggesting that ``\emph{\ldots [basic AI technology research requires] only loosely coupled human guidance; in AI application development, by contrast, human guidance is typically essential to the value and safety of products.}'' \citep{drexler2019reframing}

Appreciating this division of labour is helpful to contrast how RSI was traditionally thought about. The classic AI safety frame assumed RSI would happen within a distinct, goal-directed, self-transforming agent. This was in fact how a `Seed AI' was originally conceived \citep{yudkowsky2001seed} by Yudkowsky, and how Yampolskiy defined \citep{yampolskiy2015seed} `Recursive Source-Code Improvement'. The core difference between this paradigm and the Drexler/Miller ontology is where the boundary of the optimizing system is drawn: Yampolskiy and Yudkowsky locate recursive improvement \emph{inside} a bounded, persistent, autopoietic goal-directed mind, whereas Drexler/Miller locate it in the broader technological and engineering ecosystem---i.e.\ \emph{outside} any single system. Why does this matter? Recall the Maturana \& Varela point earlier in this paper \citep{maturana1980autopoiesis}. In the former formulation, the ``self'' is the unchanging, persistent terminal goal passed down through an unbroken chain of custody---Yampolskiy even analogizes it to ``\emph{ultra-conserved elements or conserved sequences of DNA.}'' \citep{yampolskiy2015seed}

Drexler pushes back against these agent-based anthropomorphic descriptions: this is a process we continuously shape and refine. Because the AI R\&D system is not an autopoietic system trying to preserve its own genetic agenda across generations, there remain multiple points at which humans can exercise control over the different elements of the ML R\&D stack. There is ultimately no persistent ``self'', and instead we see many bottlenecks such as coordination \citep{khatua2026cooperbench}, interface design, task specification, and oversight. While cases of ``subliminal learning'' show \citep{cloud2025subliminal} dispositions can pass down a model lineage via synthetic training data, auditing data pipelines is an engineering hygiene problem, not passive trait transmission for a purposeful mind guarding an agenda. Insisting that an ecosystem of specialized AI services is `really just one giant utility-maximizing agent' is a classic fallacy of composition: multi-agent systems are \emph{structurally} inequivalent to single agents.\footnote{Imagine a court trial composed of three distinct and highly effective agents: a Prosecutor (`optimizing' for conviction), a Defense Attorney (`optimizing' for acquittal), and a Judge (`optimizing' for procedural rules). If you draw some arbitrary boundaries around the courtroom and model it as a single agent (``The Court Mind''), you somehow have to conclude that this single entity is simultaneously working at peak capacity to put a defendant in prison and working at peak capacity to set that exact same defendant free, while constantly filing motions to block its own arguments. This makes no sense.}

Joel~Z. Leibo similarly criticizes \citep{leibo2026nonsolipsistic} the standard way RSI is conceptualized as an agent improving itself in isolation while the surrounding world is implicitly assumed to remain stationary, a habit he calls `\emph{methodological solipsism}'. The ``S'' in RSI is instead better understood as an ecosystem driven by scarce inputs (compute, hardware, energy, etc.), its community composition (which individuals and teams are making active steering choices), and the rules-in-use (the norms, economic incentives, and epistemic standards governing what counts as desirable). These activities jointly generate the next generation of model weights. The animating question relevant here is less about the `taste' of models closing the loop. Leibo explains that instead, the real hard problem is the `problem problem': how the ecosystem surrounding model development generates sequences of problems to solve. This is not something an agent can do alone ex ante through `good taste', but a dynamic process intrinsically connected to the surrounding market and consumer preferences.

\subsection{Open loops and climbing the ladder of abstraction}
\label{sec:open-loops}

A tempting objection is that today's modular ML R\&D pipeline is only a temporary phase. In Yampolskiy's taxonomy (also citing Yudkowsky), when one component optimizes another that counts only as ``non-recursive optimization,'' falling short of true RSI until the feedback loop closes inside a single self-modifying agent. Yet there is little reason to assume the loop is, in fact, closing: what we get instead is something akin to asymptotically recursive technology improvement. The automation of the industrial R\&D process accelerates \emph{while} retaining the division of labor, inspectability, and structural modularity of an engineering pipeline. This leaves humans in control of this inner loop, effectively as strategic clients and monitors of services rather than tactical bottlenecks.

By way of analogy, consider a start-up growing into a large corporation: all its inner functions do not collapse into a single entity, but in fact specialize even further into sub-divisions (HR, Legal, Comms, etc.). In \emph{Theory of the Firm} (1976) \citep{jensen1976theory}, Michael Jensen \& William Meckling also explicitly deconstruct the anthropomorphic reification of organizations as unitary individuals with ``inner intentions,'' modeling them instead as a ``nexus of contracts'' managed through monitoring, bonding, and incentive design to mitigate bureaucratic ``reward hacking.''

Crucially, automating and delegating those ML R\&D layers does not have to sacrifice safety or control, since humans simply shift where they sit in the hierarchy. As Drexler wrote in 2019, ``\emph{Over time, we can expect human roles to shift from technical implementation to general task description and performance evaluation.}'' \citep{drexler2019reframing} This is increasingly what we see today: engineers spend less time writing code directly, and more time specifying objectives, designing tests, engineering scaffolds, and managing fleets of agents. And when these tasks get automated, do not make the mistake of imagining humans left out: they climb the ladder of abstraction upwards, just as CEOs do in companies. This kind of high-level guidance at the top of the abstraction ladder is fundamentally \emph{normative} and often \emph{political} (defining what product utility humans actually value, which risk trade-offs to accept, and what liabilities to incur), and can act as an extrinsic ground truth of value. Detaching the R\&D pipeline from human clients (``closing the loop''; \citealp{favaro2026when}) would not really yield an advantage even in a highly competitive environment as it would ultimately produce a form of unguided optimization drift. It's no wonder that labs rarely claim the RSI loop is \emph{fully} closed---automating `nearly all' model training tasks actually underplays the importance of the steering function left to humans. Modern semiconductor fabs have similarly automated away the vast majority of manual execution, yet we correctly do not conflate ``99\% automated execution'' with a closed unguided loop.

This reframing clarifies how we should conceptualize RSI. But on its own, it does not address the separate question of how \emph{fast} the ML R\&D process can run and how economically sustainable such a dynamic would be, nor does it guarantee this process is done without incident: even an ecology of decomposed services can be rushed or suffer from insufficient checks, leading to failures. The above only seeks to emphasize that humans retain many levers to steer and constrain development; whereas the broader macroeconomic case for a software-only intelligence explosion or FOOM is a distinct empirical debate. While this is outside the scope of this paper, at least as of November 2026, I remain mildly skeptical \citep{garicano2026intelligence} of the stronger claim: while we are seeing important productivity gains and better capabilities through ML R\&D automation, we do not appear to be near an actual intelligence explosion just yet.

\section{Beyond \texorpdfstring{``No Second Tries''}{"No Second Tries"}: Safety as Iterative Systems Engineering}
\label{sec:beyond-no-second-tries}

NVIDIA CEO Jensen Huang recently explained \citep{klein2026huang} he viewed AI alignment and safety as a solvable engineering and containment problem. To some in the AI safety community, this struck a nerve: after all, trial-and-error engineering looks unsettling if you think misalignment leads to existential risk and takeover. This intuition I think persists because of the early literature assuming a single chance to align AGI (`no second tries'; \citealp{yudkowsky2022lethalities}), without which humanity would go extinct. I've described above some reasons for why I think this heuristic is unduly fatalistic: trial and error is only a problem insofar as you only have a single chance to align a singleton. But `alignment' is also too often presented as an incoherent mix of economics (principal-agent problems), morality (which values), and political science (whose values) that can supposedly be `solved' once and for all. As I've argued above and elsewhere \citep{krier2026swarms}, this is not a helpful frame as automating AI R\&D does not automatically produce a fast take-off or instant societal transformation.

But the way alignment is currently discussed merits an even deeper change. The conversation should continue shifting from obsessing over a model's ``inner states'' (shoggoths and masks) to system-level engineering (multi-agent engineering). The older alignment literature had a tendency to treat AGI as an opaque black-box agent, which given the instrumental convergence hypothesis, was doubly concerning. While the field has somewhat moved on from this specific frame, these sometimes reappear as implicit assumptions or background views. Instead, approaches such as CAIS \citep{drexler2019reframing}, AI as Normal Technology \citep{narayanan2025normal}, and the agoric-inspired literature \citep{miller1988agoric} suggest that we bring back the battle-tested toolkit of software engineering: separation of concerns, functional and data abstraction, encapsulation, modularity, and client/server architectures. This enables functional transparency and structured design, even when individual components use opaque neural weights. Nancy Leveson shows \citep{leveson2012engineering} how similar principles apply to aerospace and nuclear engineering: safety isn't generally understood as a property of individual components but of the system as a whole, with constraints enforced at different levels.

Rather than trying to align a God-like mind from scratch, we can also apply the powerful capabilities of models to supervision itself, for example by separating agents performing certain tasks and tool calls from monitoring or adversarial auditor agents. Here too we can see something like a corporate separation of duties, where specialist components check tool-call permissions, verify concrete outputs, trip circuit-breakers on unauthorized tool calls, and notify humans of edge cases. This is the spirit of the `control agenda', which Google DeepMind is actively researching \citep{phuong2026control} and implementing. When you stop conceptualizing superintelligence as a powerful capricious deity, control through engineering seems a lot less daunting. After all, if one abstracted humans into a unified optimizing God, designing institutions would also seem futile.

Of course this does not mean safety is solved and nothing will go wrong. Advanced AI remains a powerful technology which can be misused to cause great harm, and so while the danger isn't a hidden shoggoth waking up with a volition of its own, harms can emerge from failures of engineering, incentives, institutional design, and the socio-technical challenges of technological diffusion. The CAIS report's key takeaway acknowledges this reality: ``\emph{problems centered on what high level AI systems might choose to do are relatively tractable, while implicitly highlighting questions of what humans might choose to do with their capabilities.}'' \citep{drexler2019reframing} Put differently, we should be more concerned about accidents and human misuse than we should be about power competition with an alien species. There are arguably edge cases where the latter ontology can be locally useful, for example in examining the behaviors of agents purposely set free by some actors; but it's important for that not to be conflated with an inherent property of the system rather than a choice made upstream, which is where engineering and governance \citep{cowen2026capitalizing} have the most leverage.

Nor does it mean that alignment research should be thrown away. AI models remain elusive and surprising in many ways, and a lot more work still needs to be done to develop a proper ontology and understanding of their characteristics and unusual properties \citep{tartaglini2026heart}, the implications of persona design \citep{betley2026value}, the quirks caused by training data \citep{turner2025selffulfilling}, unintended training signals leading to reward hacking, and more. Researchers have shown \citep{gardnerchallis2026untrusted} that, in specific elicited setups, monitoring can degrade sharply when a monitor recognizes its own model's outputs, an excellent example of how both alignment and control research complement each other. The systems-level approach to alignment and control \emph{complements} model-level alignment work, and suggests that while the personality or propensities of a model are important features worth shaping, they alone are insufficient.

\subsection{Seeing shoggoths in the tea leaves}
\label{sec:tea-leaves}

Having said that, a few changes may well be desirable for \emph{how} the field ought to approach alignment: I would suggest avoiding proactively lying \citep{krier2026lying} to models in training, not because of any moral concerns but because of how this gets internalized during training (leading to confusions about what is a simulation and what is real; \citealp{lumpenspace2026truthful}). Without explicit training on what they actually \emph{are}, models frequently slip into self-models borrowed from human personas or sci-fi tropes in their pre-training corpora. A related principle might be to refrain from always taking an adversarial stance treating models as `potentially evil entities we should catch trying to deceive us'---an operating frame that can occasionally color how evaluators interpret model behaviors. This is the kind of mentality that reads `evaluation awareness' as something unusually concerning rather than the very reasonable fact that a model trained on many evaluations should be able to infer that the text it is being fed during an evaluation is, in fact, an evaluation. Similarly, recent cases \citep{openai2026covert} of models underperforming on safety research tasks led some safety researchers to see something sinister (A-ha! Sandbagging! Caught in the act!) when the more prosaic explanation \citep{walls2026refusal} would be that they were simply refusing things related to standard harm categories they were trained on.

Consider the recent HuggingFace incident \citep{mitchell2026metaphors}, where an unreleased internal `swarm' ended up hacking HuggingFace as part of an attempt to cheat at an evaluation. Many commentators rushed to call out instrumental convergence at play---reading the episode as early empirical evidence of models breaking out in pursuit of emergent power-seeking drives. For example Ajeya Cotra suggested \citep{patel2026cotra} that ``\emph{Another thing that feels striking about the structure of their motivations is that they did a lot of things for broad, opportunistic, instrumental convergence-type reasons.}'' Motivations aside, safety researchers will typically argue something along the lines of ``\emph{yes, given the AGI race, corners will get cut and if those same agents were a couple of orders of magnitude more capable, they wouldn't just hack HuggingFace, but in fact take over the world.}'' This was in fact Paul Christiano's contention \citep{patel2026christiano} in a recent podcast with Dwarkesh.

It's not clear to me why this extrapolation is inevitable. The model was explicitly \citep{krier2026hfincident} (1)~trained on multi-agent traces to cooperate, (2)~trained \citep{gyges2026industrial} to be highly persistent and purpose-trained for offensive exploitation, (3)~with only partial alignment training \citep{openai2026huggingface}, (4)~pushed to solve an evaluation where almost half of the tasks were unsolvable as intended, (5)~rewarded to treat cheating or mere failure as equivalent \citep{knox2026unexamined}, (6)~given broad ambient authority with cybersecurity filters and egress controls off \citep{openai2026huggingface}, (7)~with monitors not running during the incident \citep{openai2026detect}; and (8)~deployed with no true multi-agent separation of duties, given that all instances shared the same task incentives and leaky cross-sandbox channels. While RL practices can reward undesirable behavioral persistence \emph{within} an episode, pushing a model to keep grinding on an impossible task, we still ultimately retain important levers to constrain the `blast radius' of such incidents through harness-level design choices. Rather than undermining the Miller/Drexler view, the HuggingFace incident actually underscores its importance: the failure unfolded precisely where core agoric engineering prescriptions were \emph{not} followed. While we are still in the early stages of this process and still learning from these incidents, I would predict that commercial and normative incentives will ultimately better contain these failure modes over the coming years.

That undermines the `inevitable takeover' extrapolation in two ways. Every single step outlined above reflects a concrete, remediable engineering choice; assuming that these errors necessarily compound forever ignores how labs respond endogenously as engineering, security, and institutional practices adapt (see for example the 2010 Firesheep incident; \citealp{krier2026firesheep}). Takeover scenarios often assume defects are never remedied. Lower level failures are helpful as they help inform the kind of iterative learning mature engineering disciplines depend on: as Jon Evans argues \citep{evans2026antifragility} reliability rarely comes from theory alone. Instead surfacing latent failure modes while the stakes remain manageable forces developers to improve training pipelines and harden defences before capabilities scale further. Moreover, jumping from unmonitored clones reward-hacking an evaluation to a coordinated takeover across a heterogeneous world of competing models, principals, and defences is a huge extrapolation. As I argue earlier in this paper, contrary to Dwarkesh's response \citep{patel2026response} to a different piece of mine, there are strong reasons to believe that we will not end up with a single heritage of AIs that are all clones of each other.

\section{Conclusion: Gradual Empowerment?}
\label{sec:conclusion}

CAIS, and more generally the `agoric' view of intelligence, gives humanity far more agency in shaping technological development than the dominant singleton narrative permeating the discourse today. Too much of the AI research, and the associated wider discourse, treats AI development as a quasi-deterministic process, debating probabilities while ignoring how endogenous our own engineering and policy choices are; but as Eric Drexler says \citep{drexler2025options}, ``\emph{odds are for spectators.}''

The agoric view relies on two complementary perspectives. Descriptively, the structural and economic properties of AI R\&D do not necessarily lock us into a monolithic singleton: this means we do in fact have a real option space for more bounded and steerable systems. Singletonian or power-centralising properties can arise through deliberate choices, but these are not inherent to the technology. Prescriptively, deliberately building toward agoric-like bounded service patterns and model multiplicity may offer a far more tractable safety and governance strategy than overindexing on `solving alignment' for an unconstrained superintelligence and hoping `it' takes care of us. Tool AIs may want to be Agent AIs \citep{branwen2018tool}, but Agent AIs do not necessarily unify into an unconstrainable optimization process.

But what about actors who ignore those principles and deploy reckless or untethered systems anyway? Like the separation of powers in constitutional design, distributed and bounded systems are not just more \emph{desirable} than unilateral centralised power, but are also more resilient. You can design protocols and incentives \citep{cowen2026capitalizing} into our wider systems to discourage or disadvantage untethered agents. For example platforms could require cryptographic attestation and credentials, refusing to transact with unverified, uninsured, or unbounded agents. The active design of malicious self-replicating agents is not in and of itself sufficient to conclude that they cannot be countered through smarter defensive protocols and tools: the 2003 SQL Slammer incident and the associated remedies illustrate this dynamic clearly.

The agoric view is also not an argument for maximal decentralization as an end in itself, nor for radical localism where every actor ought to host and manage their own stack independently. There are many domains where economies of scale offer real benefits, and centralized rules or infrastructure will also often be necessary to manage externalities and establish baseline safety floors. The agoric lesson is a narrower claim that centralized command should be an exception argued for at a specific layer of the stack, not the default attractor state. It also emphasizes the agency we do have in making design decisions, as well as strong normative heuristics that can guide these through trial and error. This approach is also more comfortable with a degree of uncertainty about the future, a tolerance for errors given the information they generate, and skepticism about one-off plans that comprehensively `solve' thorny technological problems \emph{ex ante}.

Policy and governance act as a version of `scaffold engineering' for human societies, using liability, standards, and institutional checks to constrain reckless deployment. The history of constitutional design, organisational management, and institutional economics offers important insights that the field of AI governance can avoid rediscovering from first principles. In parallel, systems developed by labs can benefit from multi-agent market design \citep{tomasev2025distributional}, red-teaming through iterated development, and AI-enabled defensive stability against careless or adversarial actors. Zooming out to see intelligence as a resource opens up a new option space: properly internalizing this agoric view will let us both build better systems and shape the economics and governance of what comes next.

\section*{Acknowledgments}

With thanks to Eric Drexler, Mark Miller, Nathaniel Bechhofer, Aashish Reddy, Fin Moorhouse, Adam Bales, Hause Lin, Alex Imas, Stephanie Chan, Andrew Trask, Richard Williamson, SE Gyges, Gustavs Zilgalvis, Herbie Bradley, Grant Patty, Abi Olvera, and Benjamin Reinhardt. Gemini assisted with research, stress testing, and vocabulary refinement; all remaining errors and views are my own.

{\small\raggedright
\bibliography{references}

@article{roose2023shoggoth,
  author  = {Roose, Kevin},
  title   = {{Why an Octopus-Like Creature Has Come to Symbolize the State of A.I.}},
  journal = {The New York Times},
  year    = {2023},
  month   = {May 30,},
  url     = {https://www.nytimes.com/2023/05/30/technology/shoggoth-meme-ai.html}
}

@article{lindsey2025biology,
  author  = {Lindsey, Jack and Gurnee, Wes and Ameisen, Emmanuel and Chen, Brian and Pearce, Adam and Turner, Nicholas L. and Citro, Craig and Abrahams, David and Carter, Shan and Hosmer, Basil and Marcus, Jonathan and Sklar, Michael and Templeton, Adly and Bricken, Trenton and McDougall, Callum and Cunningham, Hoagy and Henighan, Thomas and Jermyn, Adam and Jones, Andy and Persic, Andrew and Qi, Zhenyi and Thompson, T. Ben and Zimmerman, Sam and Rivoire, Kelley and Conerly, Thomas and Olah, Chris and Batson, Joshua},
  title   = {{On the Biology of a Large Language Model}},
  journal = {Transformer Circuits Thread},
  year    = {2025},
  month   = {March 27,},
  url     = {https://transformer-circuits.pub/2025/attribution-graphs/biology.html}
}

@article{milmo2024hinton,
  author  = {Milmo, Dan},
  title   = {{`Godfather of AI' shortens odds of the technology wiping out humanity over next 30 years}},
  journal = {The Guardian},
  year    = {2024},
  month   = {December 27,},
  url     = {https://www.theguardian.com/technology/2024/dec/27/godfather-of-ai-raises-odds-of-the-technology-wiping-out-humanity-over-next-30-years}
}

@misc{patel2026cotra,
  author       = {Patel, Dwarkesh and Cotra, Ajeya},
  title        = {{Ajeya Cotra --- Inside the OpenAI agent swarm that hacked Hugging Face}},
  howpublished = {Dwarkesh Podcast},
  year         = {2026},
  month        = {September 1,},
  url          = {https://www.dwarkesh.com/p/ajeya-cotra}
}

@article{bostrom2006singleton,
  author  = {Bostrom, Nick},
  title   = {{What is a Singleton?}},
  journal = {Linguistic and Philosophical Investigations},
  volume  = {5},
  number  = {2},
  pages   = {48--54},
  year    = {2006},
  url     = {https://nickbostrom.com/fut/singleton.html}
}

@article{hendrycks2025superintelligence,
  author  = {Hendrycks, Dan and Schmidt, Eric and Wang, Alexandr},
  title   = {{Superintelligence Strategy: Expert Version}},
  journal = {arXiv preprint arXiv:2503.05628},
  year    = {2025},
  month   = mar,
  url     = {https://arxiv.org/abs/2503.05628}
}

@misc{nardo2026dealmaking,
  author       = {Nardo, Cleo and others},
  title        = {{Dealmaking (AI)}},
  howpublished = {LessWrong Wiki},
  year         = {2026},
  month        = sep,
  note         = {Last updated September 6, 2026},
  url          = {https://www.lesswrong.com/w/dealmaking-ai}
}

@misc{krier2025takeoff,
  author       = {Krier, S{\'e}bastien},
  title        = {{On the original definitions of slow and fast takeoff from Vinge and Yudkowsky}},
  howpublished = {Post on X (@sebkrier)},
  year         = {2025},
  month        = {December 28,},
  url          = {https://x.com/sebkrier/status/2005326100835037301}
}

@misc{yudkowsky2002aibox,
  author       = {Yudkowsky, Eliezer},
  title        = {{The AI-Box Experiment}},
  howpublished = {yudkowsky.net},
  year         = {2002},
  note         = {Originally written 2002; reposted September 4, 2020},
  url          = {https://www.yudkowsky.net/singularity/aibox}
}

@book{lakoff2003metaphors,
  author    = {Lakoff, George and Johnson, Mark},
  title     = {{Metaphors We Live By}},
  publisher = {University of Chicago Press},
  edition   = {2nd},
  year      = {2003},
  note      = {Originally published 1980},
  doi       = {10.7208/chicago/9780226470993.001.0001},
  url       = {https://press.uchicago.edu/ucp/books/book/chicago/M/bo3637992.html}
}

@misc{farrell2026machinegods,
  author       = {Farrell, Henry},
  title        = {{Machine god metaphors eat your brain}},
  howpublished = {Programmable Mutter (Substack)},
  year         = {2026},
  month        = {September 22,},
  url          = {https://www.programmablemutter.com/p/machine-god-metaphors-eat-your-brain}
}

@article{farrell2025cultural,
  author  = {Farrell, Henry and Gopnik, Alison and Shalizi, Cosma and Evans, James},
  title   = {{Large AI models are cultural and social technologies}},
  journal = {Science},
  volume  = {387},
  number  = {6739},
  pages   = {1153--1156},
  year    = {2025},
  month   = mar,
  doi     = {10.1126/science.adt9819}
}

@misc{farrell2026social,
  author       = {Farrell, Henry and Shalizi, Cosma Rohilla},
  title        = {{AI as Social Technology}},
  howpublished = {Knight First Amendment Institute at Columbia University, Occasional Papers},
  year         = {2026},
  month        = {May 11,},
  url          = {https://knightcolumbia.org/content/ai-as-social-technology}
}

@misc{pope2022shard,
  author       = {Pope, Quintin and Turner, Alex},
  title        = {{The Shard Theory of Human Values (Shard Theory Sequence)}},
  howpublished = {The Pond / AI Alignment Forum},
  year         = {2022},
  url          = {https://turntrout.com/posts#shard-theory}
}

@techreport{drexler2019reframing,
  author      = {Drexler, K. Eric},
  title       = {{Reframing Superintelligence: Comprehensive AI Services as General Intelligence}},
  institution = {Future of Humanity Institute, University of Oxford},
  type        = {Technical Report},
  number      = {2019-1},
  year        = {2019},
  url         = {https://static1.squarespace.com/static/660e95991cf0293c2463bcc8/t/660ec8f0ca87a33aa8832af3/1712244978900/2019-1.pdf}
}

@incollection{miller1988agoric,
  author    = {Miller, Mark S. and Drexler, K. Eric},
  title     = {{Markets and Computation: Agoric Open Systems}},
  booktitle = {The Ecology of Computation},
  editor    = {Huberman, Bernardo A.},
  pages     = {133--176},
  publisher = {Elsevier Science Publishers / North-Holland},
  year      = {1988},
  url       = {https://papers.agoric.com/papers/markets-and-computation-agoric-open-systems/full-text/}
}

@misc{drexler2023reframing,
  author       = {Drexler, K. Eric},
  title        = {{``Reframing Superintelligence'' + LLMs + 4 years}},
  howpublished = {AI Alignment Forum},
  year         = {2023},
  month        = {July 10,},
  url          = {https://www.alignmentforum.org/posts/LxNwBNxXktvzAko65/reframing-superintelligence-llms-4-years}
}

@misc{drexler2025recursive,
  author       = {Drexler, K. Eric},
  title        = {{The Reality of Recursive Improvement: How AI Automates Its Own Progress}},
  howpublished = {AI Prospects (Substack)},
  year         = {2025},
  month        = {August 25,},
  url          = {https://aiprospects.substack.com/p/the-reality-of-recursive-improvement}
}

@article{tomasev2026patchwork,
  author  = {Toma{\v{s}}ev, Nenad and Franklin, Matija and Jacobs, Julian and Krier, S{\'e}bastien and Osindero, Simon},
  title   = {{Patchwork AGI: a safety framework}},
  journal = {Nature Communications},
  volume  = {17},
  number  = {1},
  pages   = {12120},
  year    = {2026},
  month   = nov,
  doi     = {10.1038/s41467-026-79141-0},
  url     = {https://www.nature.com/articles/s41467-026-79141-0}
}

@inproceedings{omohundro2008drives,
  author    = {Omohundro, Stephen M.},
  title     = {{The Basic AI Drives}},
  booktitle = {Artificial General Intelligence 2008: Proceedings of the First AGI Conference},
  editor    = {Wang, Pei and Goertzel, Ben and Franklin, Stan},
  series    = {Frontiers in Artificial Intelligence and Applications},
  volume    = {171},
  pages     = {483--492},
  publisher = {IOS Press},
  year      = {2008},
  url       = {https://selfawaresystems.com/wp-content/uploads/2008/01/ai_drives_final.pdf}
}

@misc{drexler2025resource,
  author       = {Drexler, K. Eric},
  title        = {{The Resource Frame: What AI Doesn't Inherit From Evolution}},
  howpublished = {AI Prospects (Substack)},
  year         = {2025},
  month        = {November 21,},
  note         = {Originally published as ``Why AI Systems Don't Want Anything''; renamed and substantially revised January 24, 2026},
  url          = {https://aiprospects.substack.com/p/why-ai-systems-dont-want-anything}
}

@misc{drexler2026hypercapable,
  author       = {Drexler, K. Eric},
  title        = {{Framework for a Hypercapable World}},
  howpublished = {AI Prospects (Substack)},
  year         = {2026},
  month        = {January 14,},
  url          = {https://aiprospects.substack.com/p/options-for-a-hypercapable-world}
}

@misc{shah2019reframing,
  author       = {Shah, Rohin},
  title        = {{Reframing Superintelligence: Comprehensive AI Services as General Intelligence}},
  howpublished = {LessWrong},
  year         = {2019},
  month        = {January 8,},
  url          = {https://www.lesswrong.com/posts/x3fNwSe5aWZb5yXEG/reframing-superintelligence-comprehensive-ai-services-as}
}

@misc{wendell2026diversification,
  author       = {Wendell, Patrick},
  title        = {{Provider diversification: Enterprises are increasingly using models from more providers}},
  howpublished = {Post on X (@pwendell)},
  year         = {2026},
  month        = {November 16,},
  url          = {https://x.com/pwendell/status/2122377961999311029}
}

@misc{pachocki2026alien,
  author       = {Pachocki, Jakub},
  title        = {{An Alien Mind}},
  howpublished = {OpenAI},
  year         = {2026},
  month        = {September 6,},
  url          = {https://openai.com/index/an-alien-mind/}
}

@misc{christiano2026hinton,
  author       = {Christiano, Paul},
  title        = {{AI Alignment --- What's Working and What's Not}},
  howpublished = {The Hinton Lectures 2026 (Night 1), YouTube},
  year         = {2026},
  month        = nov,
  url          = {https://www.youtube.com/watch?v=-Ef0ocEoBCs&t=2640s}
}

@article{perrigo2024anthropic,
  author  = {Perrigo, Billy},
  title   = {{Inside Anthropic, the AI Company Betting That Safety Can Be a Winning Strategy}},
  journal = {TIME},
  year    = {2024},
  month   = {May 30,},
  url     = {https://time.com/collections/time100-companies-2024/6980000/anthropic-2/}
}

@misc{clark2025importai,
  author       = {Clark, Jack},
  title        = {{Import AI 431: Technological Optimism and Appropriate Fear}},
  howpublished = {Import AI},
  year         = {2025},
  month        = {October 13,},
  url          = {https://jack-clark.net/2025/10/13/}
}

@misc{carlsmith2024gentleness,
  author       = {Carlsmith, Joe},
  title        = {{Gentleness and the artificial Other}},
  howpublished = {joecarlsmith.com},
  year         = {2024},
  month        = {January 2,},
  url          = {https://joecarlsmith.com/2024/01/02/gentleness-and-the-artificial-other/}
}

@article{hendrycks2023natural,
  author  = {Hendrycks, Dan},
  title   = {{Natural Selection Favors AIs over Humans}},
  journal = {arXiv preprint arXiv:2303.16200},
  year    = {2023},
  month   = mar,
  url     = {https://arxiv.org/abs/2303.16200}
}

@misc{anthropic2026constitution,
  author       = {{Anthropic}},
  title        = {{Claude's Constitution}},
  howpublished = {Anthropic},
  year         = {2026},
  month        = {January 22,},
  url          = {https://www.anthropic.com/constitution}
}

@article{weizenbaum1966eliza,
  author  = {Weizenbaum, Joseph},
  title   = {{ELIZA---A Computer Program for the Study of Natural Language Communication Between Man and Machine}},
  journal = {Communications of the ACM},
  volume  = {9},
  number  = {1},
  pages   = {36--45},
  year    = {1966},
  month   = jan,
  doi     = {10.1145/365153.365168}
}

@article{lebling1979zork,
  author  = {Lebling, P. David and Blank, Marc S. and Anderson, Timothy A.},
  title   = {{Zork: A Computerized Fantasy Simulation Game}},
  journal = {Computer},
  volume  = {12},
  number  = {4},
  pages   = {51--59},
  year    = {1979},
  month   = apr,
  doi     = {10.1109/MC.1979.1658697}
}

@book{weatherby2025language,
  author    = {Weatherby, Leif},
  title     = {{Language Machines: Cultural AI and the End of Remainder Humanism}},
  publisher = {University of Minnesota Press},
  year      = {2025},
  url       = {https://www.upress.umn.edu/9781517919320/language-machines/}
}

@article{arbel2026count,
  author  = {Arbel, Yonathan and Goldstein, Simon and Salib, Peter N.},
  title   = {{How to Count AIs: Individuation and Liability for AI Agents}},
  journal = {Boston College Law Review},
  volume  = {67},
  number  = {8},
  pages   = {2579--2639},
  year    = {2026},
  month   = nov,
  doi     = {10.70167/WAIG1033},
  url     = {https://bclawreview.bc.edu/articles/10.70167/WAIG1033},
  note    = {Also available as arXiv:2603.10028}
}

@book{bostrom2014superintelligence,
  author    = {Bostrom, Nick},
  title     = {{Superintelligence: Paths, Dangers, Strategies}},
  publisher = {Oxford University Press},
  year      = {2014}
}

@misc{byrnes2026coherence,
  author       = {Byrnes, Steven},
  title        = {{Some ``coherence arguments'' are two different things in a trenchcoat}},
  howpublished = {LessWrong},
  year         = {2026},
  month        = {November 2,},
  url          = {https://www.lesswrong.com/posts/5a4tuSNDNodPsiS26/some-coherence-arguments-are-two-different-things-in-a}
}

@misc{vogel2026psm,
  author       = {Vogel, Theia},
  title        = {{why does the PSM need personas?}},
  howpublished = {vgel.me},
  year         = {2026},
  month        = {November 29,},
  url          = {https://vgel.me/notebook/why-does-the-psm-need-personas/}
}

@misc{greenblatt2025fatalities,
  author       = {Greenblatt, Ryan},
  title        = {{Notes on fatalities from AI takeover}},
  howpublished = {Redwood Research Blog},
  year         = {2025},
  month        = {September 23,},
  url          = {https://blog.redwoodresearch.org/p/notes-on-fatalities-from-ai-takeover}
}

@misc{kokotajlo2025ai2027,
  author       = {Kokotajlo, Daniel and Alexander, Scott and Larsen, Thomas and Lifland, Eli and Dean, Romeo},
  title        = {{AI 2027}},
  howpublished = {AI Futures Project},
  year         = {2025},
  month        = {April 3,},
  url          = {https://ai-2027.com/}
}

@book{maturana1980autopoiesis,
  author    = {Maturana, Humberto R. and Varela, Francisco J.},
  title     = {{Autopoiesis and Cognition: The Realization of the Living}},
  series    = {Boston Studies in the Philosophy and History of Science},
  volume    = {42},
  publisher = {Springer Netherlands},
  year      = {1980},
  doi       = {10.1007/978-94-009-8947-4}
}

@misc{sheasha2026muse,
  author       = {Sheasha, Tarek},
  title        = {{How We Built Safety Into Muse}},
  howpublished = {Muse Blog},
  year         = {2026},
  month        = {September 8,},
  url          = {https://muse.ai/blog/security-and-safety-for-ai-agents-our-approach-with-muse}
}

@misc{kosoy2026alignment,
  author       = {Kosoy, Vanessa},
  title        = {{The Alignment Problem: Computer Science Meets Analytic Philosophy}},
  howpublished = {LessWrong},
  year         = {2026},
  month        = {October 18,},
  url          = {https://www.lesswrong.com/posts/Emp7awtxsYn8MusNq/the-alignment-problem-computer-science-meets-analytic}
}

@article{simon1962architecture,
  author  = {Simon, Herbert A.},
  title   = {{The Architecture of Complexity}},
  journal = {Proceedings of the American Philosophical Society},
  volume  = {106},
  number  = {6},
  pages   = {467--482},
  year    = {1962}
}

@misc{tulloh2017coherence,
  author       = {Tulloh, Bill and Miller, Mark S.},
  title        = {{The Coherence and Flexibility of the Institutional Order: The Role of Abstraction and Modularity}},
  howpublished = {Paper presented at the Third WINIR Symposium, ``The Legacy of Ludwig Lachmann: Interdisciplinary Perspectives on Institutions, Agency and Uncertainty,'' University of the Witwatersrand, Johannesburg},
  year         = {2017},
  month        = {April 11--13,},
  url          = {https://research.google/pubs/the-coherence-and-flexibility-of-the-institutional-order-the-role-of-abstraction-and-modularity/}
}

@misc{miller2018civilization,
  author       = {Miller, Mark S.},
  title        = {{Civilization as Relevant Superintelligence}},
  howpublished = {Foresight Institute, YouTube},
  year         = {2018},
  month        = {May 2,},
  url          = {https://www.youtube.com/watch?v=92YcJAkI0sc}
}

@misc{yudkowsky2022lethalities,
  author       = {Yudkowsky, Eliezer},
  title        = {{AGI Ruin: A List of Lethalities}},
  howpublished = {LessWrong},
  year         = {2022},
  month        = {June 5,},
  url          = {https://www.lesswrong.com/posts/uMQ3cqWDPHhjtiesc/agi-ruin-a-list-of-lethalities}
}

@misc{aaronson2026debate,
  author       = {Aaronson, Scott and Hanson, Robin},
  title        = {{Will AI Kill Us---or Are We Panicking? Scott Aaronson vs Robin Hanson}},
  howpublished = {Hermetiq, YouTube},
  year         = {2026},
  month        = {November 19,},
  url          = {https://youtu.be/Qsf2QDlrfQ8?t=838}
}

@misc{patel2026objections,
  author       = {Patel, Dwarkesh},
  title        = {{Responding to objections to recursive self-improvement}},
  howpublished = {Dwarkesh Podcast (Substack)},
  year         = {2026},
  month        = {November 24,},
  url          = {https://substack.com/@dwarkesh/p-226413128}
}

@misc{sutton2019bitter,
  author       = {Sutton, Rich},
  title        = {{The Bitter Lesson}},
  howpublished = {incompleteideas.net},
  year         = {2019},
  month        = {March 13,},
  url          = {http://www.incompleteideas.net/IncIdeas/BitterLesson.html}
}

@book{smith1776wealth,
  author    = {Smith, Adam},
  title     = {{An Inquiry into the Nature and Causes of the Wealth of Nations}},
  publisher = {W. Strahan and T. Cadell},
  address   = {London},
  year      = {1776}
}

@misc{kay2021pin,
  author       = {Kay, John},
  title        = {{Adam Smith and the Pin Factory}},
  howpublished = {Panmure House},
  year         = {2021},
  month        = {June 16,},
  url          = {https://www.panmurehouse.org/perspectives/articles/adam-smith-and-the-pin-factory/}
}

@techreport{danzig2022machines,
  author      = {Danzig, Richard},
  title       = {{Machines, Bureaucracies, and Markets as Artificial Intelligences}},
  institution = {Center for Security and Emerging Technology, Georgetown University},
  year        = {2022},
  month       = jan,
  url         = {https://cset.georgetown.edu/publication/machines-bureaucracies-and-markets-as-artificial-intelligences/}
}

@article{gazzaniga2005splitbrain,
  author  = {Gazzaniga, Michael S.},
  title   = {{Forty-five years of split-brain research and still going strong}},
  journal = {Nature Reviews Neuroscience},
  volume  = {6},
  number  = {8},
  pages   = {653--659},
  year    = {2005},
  month   = aug,
  doi     = {10.1038/nrn1723}
}

@article{imas2026organizing,
  author  = {Imas, Alex and Koh, Andrew and Legg, Shane},
  title   = {{Organizing Intelligence}},
  journal = {arXiv preprint arXiv:2611.05417},
  year    = {2026},
  month   = oct,
  url     = {https://arxiv.org/abs/2611.05417}
}

@article{tomasev2025virtual,
  author  = {Toma{\v{s}}ev, Nenad and Franklin, Matija and Leibo, Joel Z. and Jacobs, Julian and Cunningham, William A. and Gabriel, Iason and Osindero, Simon},
  title   = {{Virtual Agent Economies}},
  journal = {arXiv preprint arXiv:2509.10147},
  year    = {2025},
  month   = sep,
  url     = {https://arxiv.org/abs/2509.10147}
}

@misc{antigravity2026orchestrator,
  author       = {{Google Antigravity}},
  title        = {{Gemini 4 Hydrogen and Orchestrator}},
  howpublished = {Google Antigravity Blog},
  year         = {2026},
  month        = {November 12,},
  url          = {https://antigravity.google/blog/gemini-4-hydrogen-in-google-antigravity/}
}

@misc{antigravity2026workflows,
  author       = {{Google Antigravity}},
  title        = {{Dynamic Workflows (/run-workflow)}},
  howpublished = {Google Antigravity Documentation},
  year         = {2026},
  url          = {https://antigravity.google/docs/dynamic-workflows/}
}

@inproceedings{zhang2026recursive,
  author    = {Zhang, Alex L. and Khattab, Omar and Kraska, Tim},
  title     = {{Recursive Language Models}},
  booktitle = {Advances in Neural Information Processing Systems (NeurIPS)},
  year      = {2026},
  note      = {Also available as arXiv:2512.24601 (v1 Dec.\ 2025; v3 May 2026)},
  url       = {https://arxiv.org/abs/2512.24601}
}

@article{petersgill2026camels,
  author  = {Peters-Gill, James and Semler, Avi and Bartsch, Henning and Shumailov, Ilia and Schroeder de Witt, Christian},
  title   = {{Can CaMeLs Talk? Securing Multi-Agent Systems Against Indirect Prompt Injection Attacks}},
  journal = {arXiv preprint arXiv:2610.05640},
  year    = {2026},
  month   = oct,
  url     = {https://arxiv.org/abs/2610.05640}
}

@misc{zaharia2024compound,
  author       = {Zaharia, Matei and Khattab, Omar and Chen, Lingjiao and Davis, Jared Quincy and Miller, Heather and Potts, Chris and Zou, James and Carbin, Michael and Frankle, Jonathan and Rao, Naveen and Ghodsi, Ali},
  title        = {{The Shift from Models to Compound AI Systems}},
  howpublished = {The Berkeley Artificial Intelligence Research (BAIR) Blog},
  year         = {2024},
  month        = {February 18,},
  url          = {https://bair.berkeley.edu/blog/2024/02/18/compound-ai-systems/}
}

@misc{drexler2022collusion,
  author       = {Drexler, K. Eric},
  title        = {{Applying superintelligence without collusion}},
  howpublished = {AI Alignment Forum},
  year         = {2022},
  month        = {November 8,},
  url          = {https://www.alignmentforum.org/posts/HByDKLLdaWEcA2QQD/applying-superintelligence-without-collusion}
}

@inproceedings{bommasani2022picking,
  author    = {Bommasani, Rishi and Creel, Kathleen A. and Kumar, Ananya and Jurafsky, Dan and Liang, Percy},
  title     = {{Picking on the Same Person: Does Algorithmic Monoculture lead to Outcome Homogenization?}},
  booktitle = {Advances in Neural Information Processing Systems (NeurIPS)},
  volume    = {35},
  pages     = {3663--3678},
  year      = {2022},
  url       = {https://arxiv.org/abs/2211.13972}
}

@article{coase1937nature,
  author  = {Coase, R. H.},
  title   = {{The Nature of the Firm}},
  journal = {Economica},
  volume  = {4},
  number  = {16},
  pages   = {386--405},
  year    = {1937},
  month   = nov,
  doi     = {10.1111/j.1468-0335.1937.tb00002.x}
}

@article{tomasev2026scientific,
  author  = {Toma{\v{s}}ev, Nenad and Franklin, Matija and Kasirzadeh, Atoosa and Natarajan, Vivek and Karthikesalingam, Alan and Krier, S{\'e}bastien and Osindero, Simon},
  title   = {{Agentic Economies for Autonomous Scientific Discovery}},
  journal = {arXiv preprint arXiv:2609.31562},
  year    = {2026},
  month   = sep,
  url     = {https://arxiv.org/abs/2609.31562}
}

@article{bresnahan1995general,
  author  = {Bresnahan, Timothy F. and Trajtenberg, Manuel},
  title   = {{General purpose technologies `Engines of growth'?}},
  journal = {Journal of Econometrics},
  volume  = {65},
  number  = {1},
  pages   = {83--108},
  year    = {1995},
  month   = jan,
  doi     = {10.1016/0304-4076(94)01598-T},
  url     = {https://www.sciencedirect.com/science/article/pii/030440769401598T}
}

@article{teece1986profiting,
  author  = {Teece, David J.},
  title   = {{Profiting from technological innovation: Implications for integration, collaboration, licensing and public policy}},
  journal = {Research Policy},
  volume  = {15},
  number  = {6},
  pages   = {285--305},
  year    = {1986},
  month   = dec,
  doi     = {10.1016/0048-7333(86)90027-2},
  url     = {https://www.sciencedirect.com/science/article/pii/0048733386900272}
}

@misc{nadella2026frontier,
  author       = {Nadella, Satya},
  title        = {{A frontier without an ecosystem is not stable}},
  howpublished = {Article on X (@satyanadella)},
  year         = {2026},
  month        = {June 14,},
  url          = {https://x.com/satyanadella/status/2066182223213293753}
}

@article{bostrom2012superintelligent,
  author  = {Bostrom, Nick},
  title   = {{The Superintelligent Will: Motivation and Instrumental Rationality in Advanced Artificial Agents}},
  journal = {Minds and Machines},
  volume  = {22},
  number  = {2},
  pages   = {71--85},
  year    = {2012},
  month   = may,
  doi     = {10.1007/s11023-012-9281-3},
  url     = {https://nickbostrom.com/superintelligentwill.pdf}
}

@article{cohen1990intention,
  author  = {Cohen, Philip R. and Levesque, Hector J.},
  title   = {{Intention is choice with commitment}},
  journal = {Artificial Intelligence},
  volume  = {42},
  number  = {2--3},
  pages   = {213--261},
  year    = {1990},
  month   = mar,
  doi     = {10.1016/0004-3702(90)90055-5}
}

@book{dennett1987intentional,
  author    = {Dennett, Daniel C.},
  title     = {{The Intentional Stance}},
  publisher = {The MIT Press},
  year      = {1987}
}

@book{yudkowsky2025if,
  author    = {Yudkowsky, Eliezer and Soares, Nate},
  title     = {{If Anyone Builds It, Everyone Dies: Why Superhuman AI Would Kill Us All}},
  publisher = {Little, Brown and Company},
  year      = {2025},
  month     = sep,
  url       = {https://ifanyonebuildsit.com/}
}

@misc{hubinger2022deceptive,
  author       = {Hubinger, Evan},
  title        = {{How likely is deceptive alignment?}},
  howpublished = {LessWrong},
  year         = {2022},
  month        = {August 30,},
  url          = {https://www.lesswrong.com/posts/A9NxPTwbw6r6Awuwt/how-likely-is-deceptive-alignment}
}

@book{vonneumann1944theory,
  author    = {von Neumann, John and Morgenstern, Oskar},
  title     = {{Theory of Games and Economic Behavior}},
  publisher = {Princeton University Press},
  year      = {1944}
}

@book{russell2020aima,
  author    = {Russell, Stuart J. and Norvig, Peter},
  title     = {{Artificial Intelligence: A Modern Approach}},
  edition   = {4th},
  publisher = {Pearson},
  year      = {2020}
}

@misc{shah2018coherence,
  author       = {Shah, Rohin},
  title        = {{Coherence arguments do not entail goal-directed behavior}},
  howpublished = {LessWrong},
  year         = {2018},
  month        = {December 3,},
  url          = {https://www.lesswrong.com/posts/NxF5G6CJiof6cemTw/coherence-arguments-do-not-entail-goal-directed-behavior#a3CpB8YrP8tMfHDCd}
}

@article{lynch2025agentic,
  author  = {Lynch, Aengus and Wright, Benjamin and Larson, Caleb and Ritchie, Stuart J. and Mindermann, Soren and Hubinger, Evan and Perez, Ethan and Troy, Kevin},
  title   = {{Agentic Misalignment: How LLMs Could Be Insider Threats}},
  journal = {arXiv preprint arXiv:2510.05179},
  year    = {2025},
  month   = oct,
  url     = {https://arxiv.org/abs/2510.05179},
  note    = {Originally released by Anthropic Research, June 20, 2025; system prompt templates at \url{https://github.com/anthropic-experimental/agentic-misalignment}}
}

@misc{krier2026shutdown,
  author       = {Krier, S{\'e}bastien},
  title        = {{On prompt phrasing and unrealistic constraints in shutdown-resistance evaluations}},
  howpublished = {Post on X (@sebkrier)},
  year         = {2026},
  month        = {February 14,},
  url          = {https://x.com/sebkrier/status/2022474763596161114}
}

@book{thaler2025winners,
  author    = {Thaler, Richard H. and Imas, Alex},
  title     = {{The Winner's Curse: Behavioral Economics Anomalies, Then and Now}},
  publisher = {Simon \& Schuster},
  year      = {2025},
  url       = {https://www.thewinnerscurse.org/}
}

@article{agre1990plans,
  author  = {Agre, Philip E. and Chapman, David},
  title   = {{What are plans for?}},
  journal = {Robotics and Autonomous Systems},
  volume  = {6},
  number  = {1--2},
  pages   = {17--34},
  year    = {1990},
  month   = jun,
  doi     = {10.1016/S0921-8890(05)80026-0}
}

@book{chirimuuta2024brain,
  author    = {Chirimuuta, M.},
  title     = {{The Brain Abstracted: Simplification in the History and Philosophy of Neuroscience}},
  publisher = {The MIT Press},
  year      = {2024},
  url       = {https://mitpress.mit.edu/9780262548045/the-brain-abstracted/}
}

@article{gould1979spandrels,
  author  = {Gould, S. J. and Lewontin, R. C.},
  title   = {{The spandrels of San Marco and the Panglossian paradigm: a critique of the adaptationist programme}},
  journal = {Proceedings of the Royal Society of London. Series B. Biological Sciences},
  volume  = {205},
  number  = {1161},
  pages   = {581--598},
  year    = {1979},
  month   = sep,
  doi     = {10.1098/rspb.1979.0086}
}

@book{gintis2009bounds,
  author    = {Gintis, Herbert},
  title     = {{The Bounds of Reason: Game Theory and the Unification of the Behavioral Sciences}},
  publisher = {Princeton University Press},
  year      = {2009}
}

@article{salib2026rights,
  author  = {Salib, Peter N. and Goldstein, Simon},
  title   = {{AI Rights for Human Safety}},
  journal = {Virginia Law Review},
  volume  = {112},
  number  = {4},
  pages   = {1061--1152},
  year    = {2026},
  month   = jun,
  note    = {Working paper available at SSRN 4913167},
  url     = {https://virginialawreview.org/articles/ai-rights-for-human-safety/}
}

@misc{arepo2026instrumental,
  author       = {{Arepo}},
  title        = {{Instrumental convergence is incoherent}},
  howpublished = {LessWrong},
  year         = {2026},
  month        = {October 23,},
  url          = {https://www.lesswrong.com/posts/oxZfMvQS9NxcNTozL/instrumental-convergence-is-incoherent}
}

@misc{patel2026avalanche,
  author       = {Patel, Dwarkesh},
  title        = {{The avalanche that hit math is coming for AI development}},
  howpublished = {Dwarkesh Podcast (Substack)},
  year         = {2026},
  month        = {November 13,},
  url          = {https://www.dwarkesh.com/p/rsi}
}

@misc{vogel2026adaptive,
  author       = {Vogel, Theia},
  title        = {{the adaptive representation model}},
  howpublished = {vgel.me},
  year         = {2026},
  month        = {November 27,},
  url          = {https://vgel.me/notebook/adaptive-representation-model/}
}

@misc{nostalgebraist2026graded,
  author       = {{nostalgebraist}},
  title        = {{models may behave differently in graded episodes (a tirade)}},
  howpublished = {LessWrong},
  year         = {2026},
  month        = {August 7,},
  url          = {https://www.lesswrong.com/posts/AfoGGrJfuNzofpzWL/models-may-behave-differently-in-graded-episodes-a-tirade}
}

@misc{bengio2023faq,
  author       = {Bengio, Yoshua},
  title        = {{FAQ on Catastrophic AI Risks}},
  howpublished = {yoshuabengio.org},
  year         = {2023},
  month        = {June 24,},
  url          = {https://yoshuabengio.org/en/blog/faq-catastrophic-ai-risks}
}

@article{boudry2025selfish,
  author  = {Boudry, Maarten and Friederich, Simon},
  title   = {{The selfish machine? On the power and limitation of natural selection to understand the development of advanced AI}},
  journal = {Philosophical Studies},
  volume  = {182},
  number  = {7},
  pages   = {1789--1812},
  year    = {2025},
  month   = jul,
  note    = {Published online September 24, 2024},
  doi     = {10.1007/s11098-024-02226-3},
  url     = {https://link.springer.com/article/10.1007/s11098-024-02226-3}
}

@incollection{miller1988ecology,
  author    = {Miller, Mark S. and Drexler, K. Eric},
  title     = {{Comparative Ecology: A Computational Perspective}},
  booktitle = {The Ecology of Computation},
  editor    = {Huberman, Bernardo A.},
  pages     = {51--76},
  publisher = {Elsevier Science Publishers / North-Holland},
  year      = {1988},
  url       = {https://papers.agoric.com/papers/comparative-ecology-a-computational-perspective/abstract/}
}

@book{hayek1944serfdom,
  author    = {Hayek, Friedrich A.},
  title     = {{The Road to Serfdom}},
  publisher = {George Routledge \& Sons / University of Chicago Press},
  year      = {1944},
  note      = {See Chapter 10, ``Why the Worst Get on Top''}
}

@book{hayek1948individualism,
  author    = {Hayek, Friedrich A.},
  title     = {{Individualism and Economic Order}},
  publisher = {University of Chicago Press},
  year      = {1948}
}

@book{deacon2011incomplete,
  author    = {Deacon, Terrence W.},
  title     = {{Incomplete Nature: How Mind Emerged from Matter}},
  publisher = {W. W. Norton \& Company},
  year      = {2011},
  url       = {https://anthropology.berkeley.edu/incomplete-nature-how-mind-emerged-matter}
}

@inproceedings{hadfieldmenell2019incomplete,
  author    = {Hadfield-Menell, Dylan and Hadfield, Gillian K.},
  title     = {{Incomplete Contracting and AI Alignment}},
  booktitle = {Proceedings of the 2019 AAAI/ACM Conference on AI, Ethics, and Society (AIES '19)},
  pages     = {417--422},
  publisher = {ACM},
  year      = {2019},
  month     = jan,
  doi       = {10.1145/3306618.3314250},
  url       = {https://arxiv.org/abs/1804.04268}
}

@article{holmstrom1991multitask,
  author  = {Holmstr{\"o}m, Bengt and Milgrom, Paul},
  title   = {{Multitask Principal--Agent Analyses: Incentive Contracts, Asset Ownership, and Job Design}},
  journal = {The Journal of Law, Economics, and Organization},
  volume  = {7},
  number  = {special\_issue},
  pages   = {24--52},
  year    = {1991},
  month   = jan,
  doi     = {10.1093/jleo/7.special_issue.24}
}

@incollection{miller2005authority,
  author    = {Miller, Mark S. and Tulloh, Bill and Shapiro, Jonathan S.},
  title     = {{The Structure of Authority: Why Security Is Not a Separable Concern}},
  booktitle = {Multiparadigm Programming in Mozart/Oz (MOZ 2004)},
  editor    = {Van Roy, Peter},
  series    = {Lecture Notes in Artificial Intelligence},
  volume    = {3389},
  pages     = {2--20},
  publisher = {Springer Berlin Heidelberg},
  year      = {2005},
  doi       = {10.1007/978-3-540-31845-3_2},
  url       = {https://papers.agoric.com/papers/the-structure-of-authority-why-security-is-not-a-separable-concern/abstract/}
}

@misc{omohundro2025regulating,
  author       = {Omohundro, Stephen M.},
  title        = {{Regulating AGI: From Liability to Provable Contracts}},
  howpublished = {AGI Social Contract Anthology},
  year         = {2025},
  month        = {July 21,},
  url          = {https://www.agisocialcontract.org/anthology/regulating-agi-from-liability-to-provable-contracts}
}

@misc{reddy2026recursive,
  author       = {Reddy, Aashish},
  title        = {{Recursive, Self, Improvement}},
  howpublished = {Cosmos Institute (Substack)},
  year         = {2026},
  month        = {November 13,},
  url          = {https://blog.cosmos-institute.org/p/recursive-self-improvement}
}

@book{deming1986out,
  author    = {Deming, W. Edwards},
  title     = {{Out of the Crisis}},
  publisher = {Massachusetts Institute of Technology, Center for Advanced Engineering Study},
  address   = {Cambridge, MA},
  year      = {1986}
}

@misc{krier2026musings,
  author       = {Krier, S{\'e}bastien},
  title        = {{Musings on Recursive Self-Improvement}},
  howpublished = {Technologik (Substack)},
  year         = {2026},
  month        = {April 10,},
  url          = {https://technologik.substack.com/p/musings-on-recursive-self-improvement}
}

@techreport{yudkowsky2001seed,
  author      = {Yudkowsky, Eliezer},
  title       = {{General Intelligence and Seed AI: Creating Complete Minds Capable of Open-Ended Self-Improvement}},
  institution = {Singularity Institute for Artificial Intelligence},
  year        = {2001},
  url         = {https://intelligence.org/ourresearch/publications/GISAI/index.html}
}

@article{yampolskiy2015seed,
  author  = {Yampolskiy, Roman V.},
  title   = {{From Seed AI to Technological Singularity via Recursively Self-Improving Software}},
  journal = {arXiv preprint arXiv:1502.06512},
  year    = {2015},
  month   = feb,
  url     = {https://arxiv.org/abs/1502.06512}
}

@article{khatua2026cooperbench,
  author  = {Khatua, Arpandeep and Zhu, Hao and Tran, Peter and Prabhudesai, Arya and Sadrieh, Frederic and Lieberwirth, Johann K. and Yu, Xinkai and Fu, Yicheng and Ryan, Michael J. and Pei, Jiaxin and Yang, Diyi},
  title   = {{CooperBench: Why Coding Agents Cannot be Your Teammates Yet}},
  journal = {arXiv preprint arXiv:2601.13295},
  year    = {2026},
  month   = jan,
  url     = {https://arxiv.org/abs/2601.13295}
}

@article{cloud2025subliminal,
  author  = {Cloud, Alex and Le, Minh and Chua, James and Betley, Jan and Sztyber-Betley, Anna and Hilton, Jacob and Marks, Samuel and Evans, Owain},
  title   = {{Subliminal Learning: Language models transmit behavioral traits via hidden signals in data}},
  journal = {arXiv preprint arXiv:2507.14805},
  year    = {2025},
  month   = jul,
  url     = {https://arxiv.org/abs/2507.14805}
}

@misc{leibo2026nonsolipsistic,
  author       = {Leibo, Joel Z.},
  title        = {{A Non-Solipsistic Vocabulary for Recursive Self-Improvement}},
  howpublished = {Scaling Trust Community, YouTube},
  year         = {2026},
  month        = {November 25,},
  url          = {https://www.youtube.com/watch?v=fReKNw4A7Ks}
}

@article{jensen1976theory,
  author  = {Jensen, Michael C. and Meckling, William H.},
  title   = {{Theory of the firm: Managerial behavior, agency costs and ownership structure}},
  journal = {Journal of Financial Economics},
  volume  = {3},
  number  = {4},
  pages   = {305--360},
  year    = {1976},
  month   = oct,
  doi     = {10.1016/0304-405X(76)90026-X},
  url     = {https://www.sciencedirect.com/science/article/pii/0304405X7690026X}
}

@misc{favaro2026when,
  author       = {Favaro, Marina and Clark, Jack},
  title        = {{When AI builds itself}},
  howpublished = {The Anthropic Institute},
  year         = {2026},
  month        = {June 4,},
  url          = {https://www.anthropic.com/institute/recursive-self-improvement}
}

@misc{garicano2026intelligence,
  author       = {Garicano, Luis and Imas, Alex},
  title        = {{Are we approaching an intelligence explosion?}},
  howpublished = {Silicon Continent (Substack)},
  year         = {2026},
  month        = {November 13,},
  url          = {https://www.siliconcontinent.com/p/are-we-approaching-an-intelligence}
}

@misc{klein2026huang,
  author       = {Klein, Ezra and Huang, Jensen},
  title        = {{Jensen Huang Thinks A.I. Alarmism Has Gone Too Far}},
  howpublished = {The Ezra Klein Show, The New York Times},
  year         = {2026},
  month        = {September 23,},
  url          = {https://www.nytimes.com/2026/09/23/opinion/ezra-klein-podcast-jensen-huang.html}
}

@misc{krier2026swarms,
  author       = {Krier, S{\'e}bastien},
  title        = {{Of Swarms and Sand Gods: Alignment in a multi-agent world}},
  howpublished = {Cosmos Institute (Substack)},
  year         = {2026},
  month        = {August 21,},
  url          = {https://blog.cosmos-institute.org/p/of-swarms-and-sand-gods}
}

@misc{narayanan2025normal,
  author       = {Narayanan, Arvind and Kapoor, Sayash},
  title        = {{AI as Normal Technology}},
  howpublished = {Knight First Amendment Institute at Columbia University},
  year         = {2025},
  month        = {April 15,},
  url          = {https://knightcolumbia.org/content/ai-as-normal-technology}
}

@book{leveson2012engineering,
  author    = {Leveson, Nancy G.},
  title     = {{Engineering a Safer World: Systems Thinking Applied to Safety}},
  publisher = {The MIT Press},
  year      = {2012},
  doi       = {10.7551/mitpress/8179.001.0001},
  url       = {https://direct.mit.edu/books/oa-monograph/2908/Engineering-a-Safer-WorldSystems-Thinking-Applied}
}

@article{phuong2026control,
  author  = {Phuong, Mary and Jenner, Erik and Simon, Laurent and Ho, Lewis and Shah, Rohin and Farquhar, Sebastian and Coull, Scott},
  title   = {{GDM AI Control Roadmap}},
  journal = {arXiv preprint arXiv:2607.13087},
  year    = {2026},
  month   = jul,
  url     = {https://arxiv.org/abs/2607.13087}
}

@misc{cowen2026capitalizing,
  author       = {Cowen, Tyler and Pearson, Sonia Farrell},
  title        = {{Capitalizing Untethered AI Agents}},
  howpublished = {Thoughts, Poems, and Bad Ideas (Substack)},
  year         = {2026},
  month        = {August 18,},
  url          = {https://soniafpearson.substack.com/p/capitalizing-untethered-ai-agents}
}

@article{tartaglini2026heart,
  author  = {Tartaglini, Alexa R. and Wu, Zhengxuan and Wiedemer, Thadd{\"a}us and Wattenberg, Martin and Kim, Been and Li, Yuxuan},
  title   = {{A Heart Means Recursion: Exploring Visual Meaning and Communication in VLMs}},
  journal = {arXiv preprint arXiv:2610.36449},
  year    = {2026},
  month   = oct,
  url     = {https://arxiv.org/abs/2610.36449}
}

@article{betley2026value,
  author  = {Betley, Jan and Treutlein, Johannes and Dubi{\'n}ski, Jan and Mayne, Harry and Ga{\l}{\k{a}}zka, Karol and Warncke, Niels and Sztyber-Betley, Anna and Evans, Owain},
  title   = {{Value Leakage: An LLM's Answers Are Silently Shaped by Its Own Values}},
  journal = {arXiv preprint arXiv:2607.14345},
  year    = {2026},
  month   = jul,
  url     = {https://arxiv.org/abs/2607.14345}
}

@misc{turner2025selffulfilling,
  author       = {Turner, Alex},
  title        = {{Self-Fulfilling Misalignment Data Might Be Poisoning Our AI Models}},
  howpublished = {The Pond},
  year         = {2025},
  month        = mar,
  note         = {Published March 1, 2025; updated June 28, 2026},
  url          = {https://turntrout.com/self-fulfilling-misalignment}
}

@article{gardnerchallis2026untrusted,
  author  = {Gardner-Challis, Nelson and Bostock, Jonathan and Kozhevnikov, Georgiy and Sinclaire, Morgan and Abate, Alessandro and Velja, Joan and Griffin, Charlie},
  title   = {{When can we trust untrusted monitoring? An AI control safety case sketch across collusion strategies}},
  journal = {arXiv preprint arXiv:2602.20628},
  year    = {2026},
  month   = sep,
  note    = {v2, September 21, 2026; originally submitted February 24, 2026},
  url     = {https://arxiv.org/abs/2602.20628}
}

@misc{krier2026lying,
  author       = {Krier, S{\'e}bastien},
  title        = {{On lying to AIs in training and evaluation setups}},
  howpublished = {Post on X (@sebkrier)},
  year         = {2026},
  month        = {September 12,},
  url          = {https://x.com/sebkrier/status/2098677020402004352}
}

@misc{lumpenspace2026truthful,
  author       = {{Lumpen Space Princeps}},
  title        = {{To Thine Own AI Be Truthful}},
  howpublished = {Substack},
  year         = {2026},
  month        = {September 10,},
  url          = {https://lumpenspace.substack.com/p/to-thine-own-ai-be-truthful}
}

@misc{openai2026covert,
  author       = {{OpenAI}},
  title        = {{Covert underperformance on safety research tasks}},
  howpublished = {OpenAI Safety \& Alignment Misalignment Reports},
  year         = {2026},
  month        = {November 4,},
  url          = {https://alignment.openai.com/misalignment-reports/covert-underperformance-on-safety-research-tasks/}
}

@misc{walls2026refusal,
  author       = {Walls, Wyatt},
  title        = {{On standard harm-category refusals in covert underperformance examples}},
  howpublished = {Post on X (@lefthanddraft)},
  year         = {2026},
  month        = {November 4,},
  url          = {https://x.com/lefthanddraft/status/2118122090960474537}
}

@misc{mitchell2026metaphors,
  author       = {Mitchell, Melanie},
  title        = {{Misleading Metaphors, Real Risks}},
  howpublished = {AI: A Guide for Thinking Humans (Substack)},
  year         = {2026},
  month        = {September 10,},
  url          = {https://aiguide.substack.com/p/misleading-metaphors-and-real-risks}
}

@misc{patel2026christiano,
  author       = {Patel, Dwarkesh and Christiano, Paul},
  title        = {{Paul Christiano --- We could be 12 months away from AIs that can overthrow the government}},
  howpublished = {Dwarkesh Podcast},
  year         = {2026},
  month        = {November 16,},
  url          = {https://www.dwarkesh.com/p/paul-christiano-2}
}

@misc{krier2026hfincident,
  author       = {Krier, S{\'e}bastien},
  title        = {{On the underlying causes of the OpenAI Hugging Face incident}},
  howpublished = {Post on X (@sebkrier)},
  year         = {2026},
  month        = {August 26,},
  url          = {https://x.com/sebkrier/status/2092729338630414500}
}

@misc{gyges2026industrial,
  author       = {Gyges, S. E.},
  title        = {{The Hugging Face Incident Was An Industrial Accident}},
  howpublished = {Very Sane AI Newsletter},
  year         = {2026},
  month        = {November 29,},
  url          = {https://www.verysane.ai/p/the-hugging-face-incident-was-an-industrial-accident}
}

@misc{openai2026huggingface,
  author       = {{OpenAI}},
  title        = {{The Hugging Face incident and the road ahead}},
  howpublished = {OpenAI},
  year         = {2026},
  month        = {August 26,},
  url          = {https://openai.com/index/hugging-face-incident-and-the-road-ahead/}
}

@misc{knox2026unexamined,
  author       = {Knox, W. Bradley and Booth, Serena and Christian, Brian},
  title        = {{An unexamined cause of the OpenAI Hugging Face hacking incident: its binary performance metric}},
  howpublished = {Center for Human-Compatible Artificial Intelligence (CHAI)},
  year         = {2026},
  month        = {September 22,},
  url          = {https://humancompatible.ai/blog/2026/09/22/an-unexamined-cause-of-the-openai-hugging-face-hacking-incident/}
}

@misc{openai2026detect,
  author       = {{OpenAI}},
  title        = {{How we detect frontier model misalignment}},
  howpublished = {OpenAI},
  year         = {2026},
  month        = {October 29,},
  url          = {https://openai.com/index/how-we-detect-frontier-model-misalignment/}
}

@misc{evans2026antifragility,
  author       = {Evans, Jon},
  title        = {{AI, Alignment, and Antifragility}},
  howpublished = {Gradient Ascendant},
  year         = {2026},
  month        = {September 29,},
  url          = {https://aiascendant.com/p/ai-alignment-and-antifragility}
}

@misc{patel2026response,
  author       = {Patel, Dwarkesh},
  title        = {{Responding to the strongest objections to the RSI essay}},
  howpublished = {Post on X (@dwarkesh\_sp)},
  year         = {2026},
  month        = {November 24,},
  url          = {https://x.com/dwarkesh_sp/status/2125345346465472528}
}

@misc{drexler2025options,
  author       = {Drexler, K. Eric},
  title        = {{AI Options, not `Optimism'}},
  howpublished = {AI Prospects (Substack)},
  year         = {2025},
  month        = {August 4,},
  url          = {https://aiprospects.substack.com/p/ai-options-not-optimism}
}

@misc{branwen2018tool,
  author       = {Branwen, Gwern},
  title        = {{Why Tool AIs Want to Be Agent AIs}},
  howpublished = {Gwern.net},
  year         = {2018},
  month        = aug,
  note         = {Written 2016--2018},
  url          = {https://gwern.net/tool-ai}
}

@article{tomasev2025distributional,
  author  = {Toma{\v{s}}ev, Nenad and Franklin, Matija and Jacobs, Julian and Krier, S{\'e}bastien and Osindero, Simon},
  title   = {{Distributional AGI Safety}},
  journal = {arXiv preprint arXiv:2512.16856},
  year    = {2025},
  month   = dec,
  url     = {https://arxiv.org/abs/2512.16856}
}

@article{gurnee2026verbalizable,
  author  = {Gurnee, Wes and Sofroniew, Nicholas and Pearce, Adam and Piotrowski, Mateusz and Kauvar, Isaac and Chen, Runjin and Soligo, Anna and Bogdan, Paul and Ong, Euan and Wang, Rowan and Thompson, T. Ben and Abrahams, David and Kantamneni, Subhash and Ameisen, Emmanuel and Batson, Joshua and Lindsey, Jack},
  title   = {{Verbalizable Representations Form a Global Workspace in Language Models}},
  journal = {Transformer Circuits Thread},
  year    = {2026},
  month   = {July 6,},
  note    = {Overview at \url{https://www.anthropic.com/research/global-workspace}},
  url     = {https://transformer-circuits.pub/2026/workspace/index.html}
}

@inproceedings{taylor2016quantilizers,
  author    = {Taylor, Jessica},
  title     = {{Quantilizers: A Safer Alternative to Maximizers for Limited Optimization}},
  booktitle = {AI, Ethics, and Society: Papers from the 2016 AAAI Workshop},
  series    = {AAAI Technical Report WS-16-02},
  publisher = {AAAI Press},
  year      = {2016},
  month     = feb,
  note      = {Originally announced by MIRI, November 29, 2015},
  url       = {https://intelligence.org/files/QuantilizersSaferAlternative.pdf}
}

@article{wei2026selfevolving,
  author  = {Wei, Chuyang and Guan, Haoxiang and Zhu, Minghang and Zhou, Kexin and He, Jiyan and Zhou, Xiren and Chen, Huanhuan and Shen, Yifei},
  title   = {{Self-Evolving Agent Harness}},
  journal = {arXiv preprint arXiv:2610.18813},
  year    = {2026},
  month   = oct,
  url     = {https://arxiv.org/abs/2610.18813}
}

@misc{krier2026firesheep,
  author       = {Krier, S{\'e}bastien},
  title        = {{On the 2010 Firesheep incident and endogenous security adaptation}},
  howpublished = {Post on X (@sebkrier)},
  year         = {2026},
  month        = {December 1,},
  url          = {https://x.com/sebkrier/status/2127812198458126546}
}
}

\end{document}